\documentclass[twocolumn]{article}

\usepackage{arxiv}

\usepackage[utf8]{inputenc}
\usepackage[T1]{fontenc}
\usepackage{hyperref}
\usepackage{url}
\usepackage{booktabs}
\usepackage{microtype}
\usepackage{graphicx}
\usepackage[numbers,sort&compress]{natbib}

\title{Face inversion effects in a vision--language model}
\date{}
\author{
\textbf{Jonathan Prunty}$^{1,*}$\quad
\textbf{John Burden}$^{2}$ \quad
\textbf{Patrick Quinn}$^{1}$\quad
\textbf{Lucy Cheke}$^{1}$
\vspace{12pt} \\
$^{1}$University of Cambridge \\
$^{2}$Prolific AI Research
}

\begin{document}
\twocolumn[
  \maketitle
  \begin{abstract}
  \vspace{1.5em}
  In humans, turning a face upside down makes it disproportionately difficult to recognise whose face it is. With two-tone Mooney faces, inversion can make it difficult even to see that the image depicts a face at all. Can this sensitivity to the upright arrangement of facial features arise in a system with no inbuilt preference for faces? We asked PaliGemma-3B, a general-purpose vision--language model, to categorise images as faces or objects. The model showed a face inversion effect most clearly for Mooney images, in which individual features are difficult to recognise in isolation. The effect persisted when we varied the size and position of the images, but was largely lost when we scrambled them. For greyscale photographs the effect was smaller and depended on the choice of stimuli. We also asked the model to detect faces and several familiar categories of object. Inversion impaired the detection of Mooney faces more than that of the other categories on average, although the cost was similarly large for cars. At each stage of the language model, we identified a direction in activation space along which inversion shifted face representations towards objects. By moving the representation of a face further in this direction we could induce the model to categorise it as an object. The position of a face along this axis, however, accounted for only part of the effect of inversion on the model's response. These findings suggest that sensitivity to the upright arrangement of facial features can emerge through general image--text training and leave open how far this sensitivity is specific to faces.
  \vspace{0.5em}
  \end{abstract}
  \vspace{2.5em}
]
\begingroup
\renewcommand{\thefootnote}{\fnsymbol{footnote}}
\footnotetext[1]{Corresponding author; \href{mailto:jep84@cam.ac.uk}{\texttt{jep84@cam.ac.uk}}}
\endgroup

\section*{Introduction}

Humans are face experts, and decades of research in cognitive development and neuroscience have produced a detailed account of how that expertise arises. From birth, infants preferentially orient towards face-like patterns over other similarly complex configurations \citep{johnson1991newborns, valenza1996face}, and over the first year of life perception becomes increasingly specialised for the kinds of faces they encounter most \citep{pascalis2002face, kelly2007other, johnson2015two}. The resulting system supports rapid and robust face processing, allowing familiar individuals to be recognised across the substantial variability introduced by changes in viewpoint, expression, illumination, and other everyday conditions \citep{jenkins2011variability, jenkins2011stable, burton2013has, johnston2009familiar}. This developing expertise is mirrored at the cortical level, in dedicated machinery such as the face-selective fusiform face area (FFA) \citep{kanwisher1998effect, kanwisher2006fusiform} and a characteristic electrophysiological signature, the N170 \citep{rossion2000n170, halit2003cortical}. These findings have informed an interactive account of face expertise \citep{johnson2015two, powell2018social}, in which an infant's early preference for faces helps shape the visual experience from which specialisation develops.

In infants, however, the early preference for faces and the experience of seeing them go hand in hand. It is therefore difficult to determine which aspects of face expertise require evolved, face-selective mechanisms and which could emerge through experience with a face-rich visual environment. Modern vision--language models (VLMs) offer a complementary test case \citep{radford2021learning, alayrac2022flamingo}. Built on general-purpose transformer architectures \citep{vaswani2017attention, dosovitskiy2020image}, these systems carry broad architectural and learning biases but are not designed with dedicated face-processing modules, innate preferences for faces, or other face-specific machinery. Their experience of faces comes instead from training on large collections of images and accompanying text produced by people, in which faces are common. If such a model acquires some of the signatures of human face expertise, it would show that these can arise without an inbuilt preference for faces. Whether they arise in the same way in infants is a separate question.

How much of any such specialisation would be peculiar to faces? This question is related to the longstanding debate over whether the characteristic properties of face processing reflect domain-specific specialisation or domain-general expertise \citep{kanwisher2000domain, gauthier2001development, mckone2007can, diamond1986faces}. Consider, for example, what we ask of a model when we show it a photograph of a car. To distinguish the car from a face it need never recognise it as a car. We therefore also ask how well the model can detect faces and each of several other familiar categories when asked about them individually.

A central claim of the human expertise literature is that faces are processed holistically, with the individual features encoded as part of an integrated perceptual whole \citep{tanaka1993parts, young1987configurational, farah1998special, canas2022individual}. Such processing is thought to depend on configural information, in the sense of the spatial arrangement of features across the face, as distinct from featural information about the parts themselves \citep{maurer2002many}. The most widely studied behavioural signature of holistic processing is the \textit{face inversion effect} (FIE), whereby turning a face upside down produces a disproportionately large processing impairment relative to most other object categories \citep{yin1969looking, diamond1986faces}. Its size also depends on the task. Inversion impairs the recognition of individual faces far more than the simpler judgement of whether an image shows a face at all \citep{lewis2003face}. Inversion is thought to be especially disruptive because it interferes with the computations that support holistic face representations, a phenomenon illustrated vividly by the Thatcher illusion, in which grotesque distortions of the eyes and mouth remain surprisingly difficult to detect when a face is inverted \citep{thompson1980margaret}.

This distinction between recognising a person and seeing a face at all is particularly important for the present study. Most of us have little difficulty seeing a face in an upside-down photograph. The same is less often true of a \textit{Mooney face} \citep{mooney1957age}. In these two-tone images, a patch of black that is readily seen as an eye in the context of the whole face may be quite unrecognisable in isolation (Figure~\ref{fig:stimuli_examples}). Even deciding whether the image depicts a face is therefore thought to depend heavily on integrating information across the image \citep{mckone2004isolating, canas2020stimulus}. Inverted Mooney faces often go unrecognised as faces, and even newborns prefer upright to inverted Mooney faces \citep{leo2009newborns}.

Inversion alone tells us little about the relative contributions of the features and their arrangement, since it turns both upside down \citep{maurer2002many}. If the difficulty of seeing a face upside down arises in part from a disruption of holistic processing, we would expect a larger face inversion effect for Mooney images than for greyscale photographs. We would also expect the effect to diminish if we first scrambled the images, disrupting the arrangement of the features even when the face is upright. To the extent that individual features remain recognisable after scrambling, as they often do in greyscale photographs, their orientation may still matter.

These predictions have been only partly tested in artificial neural networks. Previous work has demonstrated face inversion effects in classifiers trained for face recognition \citep{tian2022face, dobs2023behavioral, yovel2023deep}, and has shown that inversion effects can also be measured using Mooney faces \citep{zeman2024mooney}. Here we ask whether such effects arise in a model trained on general image--text data, and whether their size depends on how readily the features of a face can be recognised in isolation.

A further attraction of studying face processing in a model is that we can intervene directly on its internal representations \citep{lin2025survey, meng2022locating}. If we can identify what distinguishes the model's representation of a face from that of an object, we can ask how this distinction is affected by inversion. We can then ask whether changing the representation ourselves has the same effect on the model's answer as turning the face upside down.

We addressed these questions in PaliGemma-3B\footnote{paligemma-3b-mix-224} \citep{beyer2024paligemma}. The model showed a face inversion effect most clearly for Mooney images. The effect persisted when we varied the size and position of the images and was largely lost when we scrambled them. For greyscale photographs it was smaller and depended on the choice of stimuli. When we asked the model to detect each category in turn, inversion still impaired the detection of Mooney faces more than that of the other categories on average. Among the objects, however, Mooney cars stood out for their similarly large inversion cost.

We identified a single direction in the model's activation space along which inversion moved the representation of a face towards those of objects. By moving the representation further along this direction we could induce the model to categorise a face as an object. Yet the position of a face along this axis explained only part of the effect of inversion on the model's response. Thus, a model with no face-specific architecture acquired a sensitivity to the upright arrangement of facial features, although how far this sensitivity is peculiar to faces remains open.

\section*{Does a face-selective axis emerge in a vision--language model?}

What distinguishes the model's representation of a face from that of an object? We begin by asking whether we can capture this distinction along a single direction in the model's activation space. If so, we can follow what happens to the representation of a face along this direction when we turn it upside down, and ask whether moving it ourselves changes the model's response.

\begin{figure}[ht]
    \centering
    \includegraphics[width=0.95\linewidth]{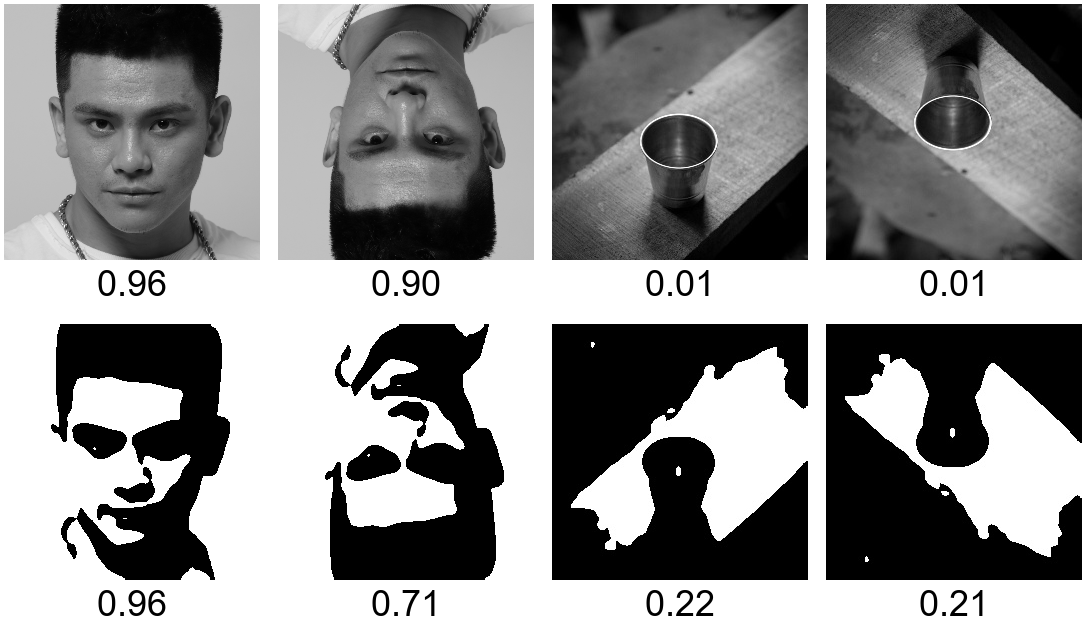}
    \caption{Example face and object stimuli alongside their inversion and Mooney transformations. Examples of scrambled control stimuli are provided in Figure~\ref{fig:stimuli_scrambled}. Each image was presented to PaliGemma alongside the prompt: ``\texttt{Is this a FACE or OBJECT?}'' Numbers beneath each image give the model's $P(\mathrm{face})$; all eight images were categorised correctly. Face image: Flickr-Faces-HQ \citep{karras2019style}, public domain. Object image: Dollar Street, Gapminder.org \citep{dollar2022}, CC BY 4.0. Both images were converted to greyscale, resized, inverted and thresholded.}
    \label{fig:stimuli_examples}
\end{figure}

\paragraph{What is a face-direction vector?}
Throughout, we probe model face processing using a simple face categorisation paradigm. PaliGemma is presented with an image depicting either a face or an object, together with the prompt: ``\texttt{Is this a FACE or OBJECT?}'' (Figure \ref{fig:stimuli_examples}). The image is resized from $256 \times 256$ to $224 \times 224$ pixels and passed to the vision encoder (SigLIP~\citep{zhai2023sigmoid}), which divides it into a $16 \times 16$ grid of patches and maps each patch onto an embedding vector. These 256 vectors then pass through the encoder's 27 transformer layers, in which every patch position can draw on information from every other. The result is a sequence of 256 image tokens, one per patch position, each of which reflects the content of its own region in the context of the whole image. The image tokens are projected into the embedding space of the language model (Gemma~\citep{team2024gemma}), and the tokens of the text prompt are appended to form a single input sequence.

At each of Gemma's 18 layers, each token in the input sequence is represented by a 2,048-dimensional activation vector, or hidden state. To obtain a single representation of the image at each stage, we average these activation vectors across the 256 image tokens. This yields one 2,048-dimensional vector per image at each of 19 processing stages. We refer to the input to the language model as stage 0 and to the outputs of layers 1--18 as stages 1--18. Each such vector can be thought of as a point in a 2,048-dimensional activation space. If the model represents two images similarly, their corresponding points should lie close together. A visual property that is systematically encoded by the model may correspond to a direction along which these points vary. We therefore ask whether the distinction between faces and objects can be captured by a \textit{face-direction vector}, defining a face--object axis in activation space.

\paragraph{Finding the face direction.}
We define the face direction at each stage as the normalised difference between the mean activations evoked by faces and objects. From a stimulus set of 10,000 source images (5,000 faces \citep{karras2019style} and 5,000 objects \citep{dollar2022}), we randomly sampled 1,000 stimuli (502 faces and 498 objects), rendered in greyscale. These were divided into a calibration set ($n=500$; 251 faces and 249 objects) and a held-out analysis set ($n=500$). Each calibration image was presented to PaliGemma using the face categorisation paradigm described above. At each stage, we averaged the activation vectors across the 256 image tokens to obtain a single 2,048-dimensional vector for each image, which we refer to as its \textit{pooled hidden state}.

We then averaged these pooled hidden states separately across face and object images. For each stage $\ell$, the face-direction vector was defined as the normalised difference between these two group means:

\begin{equation}
\mathbf{d}_{\ell}
=
\frac{
\overline{\mathbf{h}}^{\,\mathrm{face}}_{\ell}
-
\overline{\mathbf{h}}^{\,\mathrm{object}}_{\ell}
}{
\left\|
\overline{\mathbf{h}}^{\,\mathrm{face}}_{\ell}
-
\overline{\mathbf{h}}^{\,\mathrm{object}}_{\ell}
\right\|_2
}.
\label{eq:face_vector}
\end{equation}

Here, $\mathbf{h}_{\ell}$ denotes the pooled hidden state at stage $\ell$, and the overbar denotes its mean across images within each stimulus group. Thus, $\mathbf{d}_{\ell}$ is a vector of length one pointing from the mean object representation towards the mean face representation. Normalising the vector in this way separates the direction of the difference from its size. We used the same direction at a given stage for all four versions of the held-out images and their scrambled counterparts.

\paragraph{Measuring the location of a stimulus on the face--object axis.}
Now that we have defined the face direction in 2,048-dimensional activation space, we can measure where each stimulus lies along this one-dimensional axis. For a stimulus with pooled hidden state $\mathbf{h}_{\ell}$, we compute its projection onto the face direction as

\begin{equation}
p_{\ell} = \langle \mathbf{h}_{\ell}, \mathbf{d}_{\ell} \rangle.
\label{eq:face_projection}
\end{equation}

This inner product collapses the pooled hidden state to a single point on the face--object axis, with larger values of $p_{\ell}$ indicating that the stimulus is represented as more face-like, and smaller values as more object-like. Variation in the representation unrelated to this axis is ignored. We refer to this scalar value as the stimulus's \textit{face projection}.

In practice, we rescale the face projection at each stage so that it gives the stimulus's position on the face--object axis relative to the two categories:

\begin{equation}
a_{\ell} =
\frac{p_{\ell} - \mu_{O,\ell}}
{\mu_{F,\ell} - \mu_{O,\ell}}.
\label{eq:normalisation}
\end{equation}

Here, $\mu_{F,\ell}$ and $\mu_{O,\ell}$ are the mean face projections of the upright greyscale faces and objects in the calibration set, the same images that define the face direction. An axis position of 0 therefore corresponds to the mean calibration object and 1 to the mean calibration face, and a difference of 0.1 is a tenth of the distance between them (the \textit{face--object gap}). These are reference points rather than bounds, so individual images can fall outside them. The constants are estimated once per stage and held fixed for all comparisons on the original face--object axis. This puts projections on a comparable scale across stages without changing the $t$ statistics, $p$-values or standardised effect sizes for differences within a stage.

\paragraph{How effectively does the axis distinguish faces from objects?}
We first tested whether the face direction generalises to the held-out analysis set, which was not used to define or rescale the face direction. Faces and objects were strongly separated along the face--object axis at every stage (Table~\ref{tab:face_axis_separation}; Cohen's $d=5.42$--$7.52$). Separation peaked at layer 13 (Cohen's $d=7.52$), and at every stage held-out upright greyscale faces and objects lay close to the calibration means, at mean axis positions of $0.99$--$1.01$ and $0.01$--$0.03$ respectively. When the analysis was extended to also include the inverted and Mooney-transformed conditions, category separation was reduced but remained large across stages ($d=2.10$--$3.24$; layer 13: $d=3.20$). Thus, the face direction derived from the calibration images robustly separates held-out faces from objects, even when those images are transformed.

\begin{table}[htbp]
\centering
\caption{Face and object discrimination along the face--object axis for unseen images at each stage.}
\label{tab:face_axis_separation}
\begin{tabular}{lcccc}
\toprule
& \multicolumn{3}{c}{Upright intact greyscale} & All four \\
\cmidrule(lr){2-4} \cmidrule(lr){5-5}
Stage & Faces & Objects & Cohen's $d$ & Cohen's $d$ \\
\midrule
0 & $1.00$ & $0.02$ & $6.39$ & $2.83$ \\
1 & $1.00$ & $0.01$ & $6.13$ & $2.27$ \\
2 & $1.00$ & $0.01$ & $5.74$ & $2.28$ \\
3 & $1.00$ & $0.01$ & $5.42$ & $2.10$ \\
4 & $1.00$ & $0.01$ & $5.56$ & $2.31$ \\
5 & $1.00$ & $0.01$ & $5.92$ & $2.46$ \\
6 & $1.00$ & $0.01$ & $6.10$ & $2.73$ \\
7 & $1.00$ & $0.01$ & $6.32$ & $2.84$ \\
8 & $1.00$ & $0.01$ & $6.22$ & $2.87$ \\
9 & $1.00$ & $0.01$ & $6.61$ & $2.93$ \\
10 & $1.01$ & $0.01$ & $6.92$ & $3.05$ \\
11 & $1.01$ & $0.01$ & $6.95$ & $2.84$ \\
12 & $1.00$ & $0.01$ & $7.03$ & $2.86$ \\
13 & $\mathbf{+1.01}$ & $\mathbf{+0.02}$ & $\mathbf{7.52}$ & $3.20$ \\
14 & $1.01$ & $0.02$ & $7.14$ & $3.23$ \\
15 & $1.01$ & $0.02$ & $6.84$ & $3.24$ \\
16 & $1.01$ & $0.01$ & $7.24$ & $2.92$ \\
17 & $1.01$ & $0.02$ & $5.50$ & $2.79$ \\
18 & $1.01$ & $0.03$ & $7.08$ & $3.02$ \\
\midrule
Range & & & $5.42$--$7.52$ & $2.10$--$3.24$ \\
\bottomrule
\end{tabular}

  \vspace{0.5em}
{\raggedright\footnotesize
\textit{Note.} Values are from the held-out analysis set (251 faces and 249 objects). Face and object columns report mean axis positions, $a_{\ell}$, for upright greyscale images (0 and 1 are the calibration object and face means). The corresponding Cohen's $d$ indicates the separation between these categories; the final column gives category separation when all four unscrambled conditions (upright and inverted, greyscale and Mooney) are included. Bold indicates the layer with the greatest separation for upright greyscale images.\par}
\end{table}

\paragraph{How much does a full linear classifier improve on the face projection?}
We compared two linear classifiers, one trained on the pooled hidden states and the other on their projections onto a single axis. For this comparison we used all four intact versions of each of the 1,000 source images in five-fold cross-validation. We estimated the direction anew in each training set, this time including inverted and Mooney images, and kept all versions of a source image in the same fold.

Across stages, the full classifier achieved 97.0--98.0\% accuracy and the one-dimensional classifier 94.9--96.0\% (Table~\ref{tab:face_object_decoding}). On average, restricting the classifier to a single projection cost 2.05 percentage points in accuracy.

\section*{Does a vision--language model show a behavioural signature of holistic face processing?}

A model might readily distinguish faces from objects on the basis of individual features, such as an eye or a patch of skin, with little regard for their arrangement. In people, one indication that the arrangement matters is the disproportionate difficulty we have recognising whose face we are looking at when it is upside down \citep{yin1969looking, taubert2011role}. With Mooney faces, inversion can make it difficult even to see that the image depicts a face at all \citep{mckone2004isolating, canas2020stimulus}.

Would inversion likewise impair PaliGemma's ability to categorise an image as a face? We expected the effect to be especially marked for Mooney faces, where the individual features are difficult to recognise in isolation.

\paragraph{Face classification accuracy.}
For each image we examined the probability the model assigned to each of the two answers, summing over variants in capitalisation (Materials and Methods, \textit{Behavioural responses}). We refer to the proportion of this combined probability assigned to ``face'' as $P(\mathrm{face})$, or equivalently, the model's \textit{confidence that the image depicts a face}. Thus, a value of 0.9 means that the model assigned 90\% of the combined probability of the two answers to ``face''. We took the more probable of the two answers as the model's response. As Table~\ref{tab:behavioural_classification} shows, the model categorised every greyscale image correctly. Accuracy was lower for Mooney images, particularly for objects.

\begin{table}[htbp]
\centering
\caption{Classification accuracy and $P(\mathrm{face})$.}
\label{tab:behavioural_classification}
\begingroup
\small
\setlength{\tabcolsep}{5pt}
\begin{tabular}{@{} l @{\hspace{55pt}} c c @{}}
\toprule
Category & Accuracy (\%) & $P(\mathrm{face})$ (Mean $\pm$ SD) \\
\midrule
\multicolumn{3}{@{}l}{\textit{Greyscale: upright}} \\
Faces & 100.0 & $0.959 \pm 0.028$ \\
Objects & 100.0 & $0.076 \pm 0.079$ \\
\addlinespace
\multicolumn{3}{@{}l}{\textit{Greyscale: inverted}} \\
Faces & 100.0 & $0.920 \pm 0.060$ \\
Objects & 100.0 & $0.089 \pm 0.081$ \\
\addlinespace
\multicolumn{3}{@{}l}{\textit{Mooney: upright}} \\
Faces & 98.4 & $0.918 \pm 0.094$ \\
Objects & 80.3 & $0.307 \pm 0.199$ \\
\addlinespace
\multicolumn{3}{@{}l}{\textit{Mooney: inverted}} \\
Faces & 94.4 & $0.793 \pm 0.148$ \\
Objects & 85.9 & $0.300 \pm 0.188$ \\
\addlinespace
\bottomrule
\end{tabular}
\endgroup
\par\vspace{0.4em}
\begin{minipage}{\linewidth}
\footnotesize\raggedright
\textit{Note.} Values use 500 held-out source images (251 faces and 249 objects). All stimuli are unscrambled. A face response is assigned when $P(\mathrm{face})>0.5$, and an object response otherwise. Accuracy is reported separately by stimulus category.
\end{minipage}
\end{table}

\paragraph{The behavioural face inversion effect.}
Although the model categorised every greyscale image correctly in both orientations, it was less confident in its answers when the images were inverted. To compare faces and objects, we expressed confidence in the correct response, $P(\mathrm{correct})$, as $P(\mathrm{face})$ for faces and $1-P(\mathrm{face})$ for objects. For each source image, we defined the \textit{inversion cost} as the reduction in $P(\mathrm{correct})$ from upright to inverted presentation. The behavioural FIE was then defined as the difference between the mean inversion cost for faces and that for objects. Thus, positive FIE values indicate that inversion impaired face classification more than object classification.

Table~\ref{tab:behavioural_cost_decomposition} gives the inversion costs for faces and objects, and the resulting FIE, for each image type. Per-image inversion costs were compared between faces and objects using two-sided Welch $t$-tests. For greyscale stimuli, inversion reduced $P(\mathrm{correct})$ slightly more for faces (0.039) than for objects (0.014), a small but significant FIE ($\Delta=0.025$, $p<.001$, $d=0.47$). For Mooney stimuli the FIE was five times larger ($\Delta=0.132$, $p<.001$, $d=0.94$): inversion reduced $P(\mathrm{correct})$ by 0.125 for faces and had little effect on objects (mean cost $-0.007$). This amplification was confirmed by the category $\times$ inversion $\times$ image-type interaction ($\Delta=0.107$, 95\% CI $[0.081, 0.132]$, $t(494.86)=8.21$, $p<.001$, $d=0.73$).

As greyscale faces were categorised close to ceiling, an equivalent inversion cost would produce a smaller change in $P(\mathrm{correct})$ for them than for Mooney faces, which could in principle account for the amplification. On the log-odds scale, which is not compressed near ceiling, the FIE remained for both greyscale (0.46) and Mooney stimuli (1.21), and so did its amplification ($\Delta=0.76$, 95\% CI $[0.57, 0.94]$, $t(473.33)=7.95$, $p<.001$, $d=0.71$). On this scale, however, about a third of the amplification came from objects: inversion made greyscale objects slightly harder to classify (0.25 log-odds), but not Mooney objects. The amplification of the face cost alone was smaller but remained reliable ($\Delta=0.49$, 95\% CI $[0.34, 0.64]$, $t(250)=6.55$, $p<.001$).

\paragraph{Controlling for face alignment.}\label{sec:dealigned_behaviour}
The face images in our stimulus set were aligned and centred, whereas the object images were not, so an inversion effect could in principle arise from this difference in image layout alone. We therefore repeated the experiment with de-aligned stimuli, in which every greyscale image, face or object, was reduced to a random 45--80\% of its size and placed at a random position on a uniform background before the Mooney transformation and inversion. The Mooney FIE remained ($\Delta=0.167$, $p<.001$; log-odds $\Delta=1.09$; Table~\ref{tab:dealigned_cost_decomposition}), and on the log-odds scale we found no reliable difference from the original effect (1.21; difference $-0.12$, 95\% CI $[-0.33, 0.10]$, $p=.28$).

For de-aligned greyscale images, inversion reduced the log-odds of a correct response by similar amounts for faces and objects (0.36 and 0.34). The greyscale FIE was no longer reliable on either scale ($\Delta=0.003$, $p=.53$ for probability and $\Delta=0.03$, 95\% CI $[-0.11, 0.16]$ for log-odds). The difference between the Mooney and greyscale FIEs was consequently larger for the de-aligned images (1.07 compared with 0.76 log-odds).

\begin{figure}[t]
  \centering
  \includegraphics[width=\columnwidth]{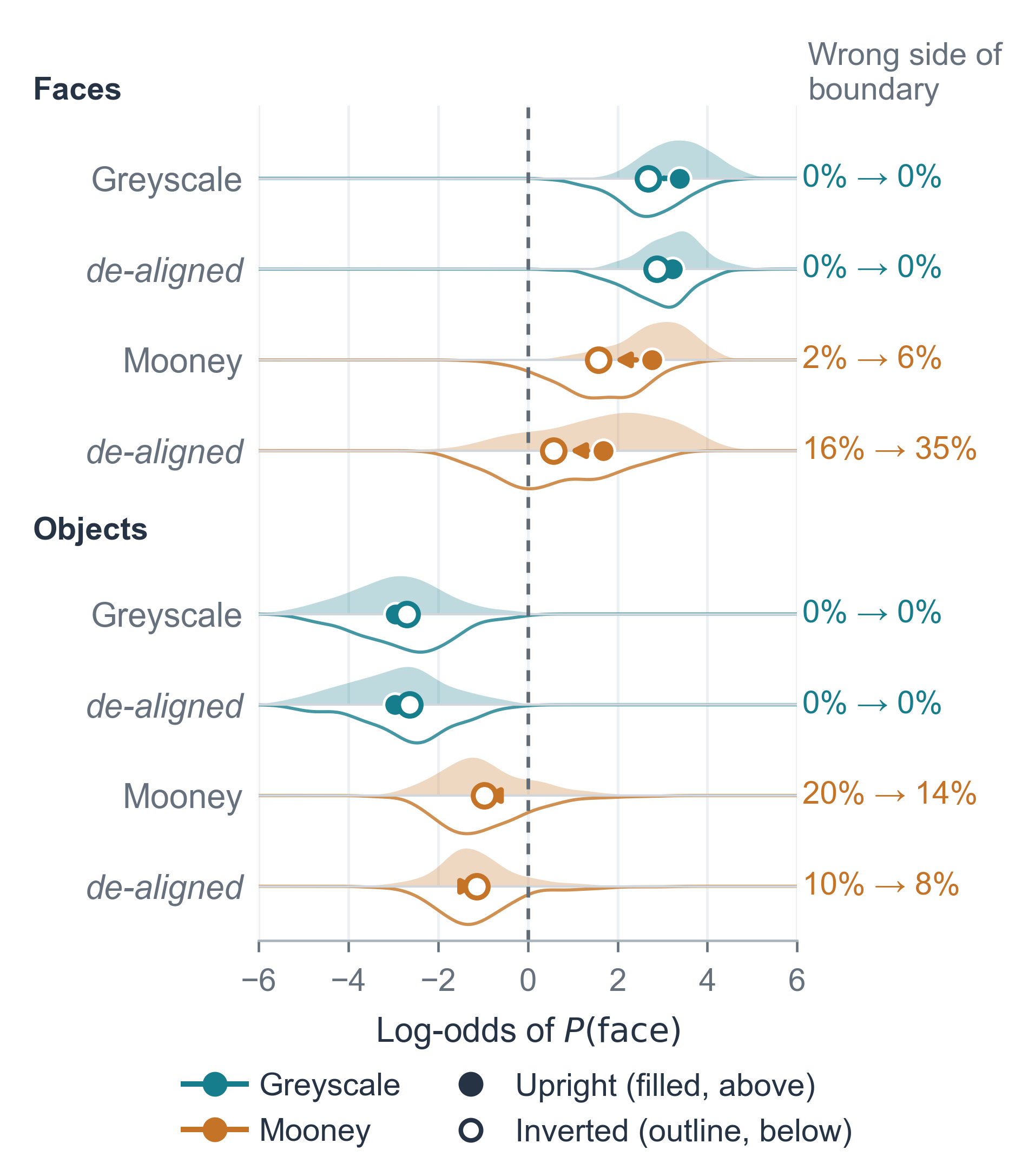}
  \caption{\textbf{Inversion shifted Mooney faces by a similar amount with and without de-alignment, but more de-aligned faces crossed the decision boundary.} Distributions across held-out source images (251 faces and 249 objects) of the log-odds of $P(\mathrm{face})$, for original and de-aligned greyscale and Mooney stimuli. In each row, the filled distribution above the line shows upright images and the outlined distribution below it shows inverted images; markers give the means, and arrows run from the upright to the inverted mean. The dashed line marks $P(\mathrm{face})=0.5$. Numbers on the right give the percentage of images on the wrong side of this boundary (faces with $P(\mathrm{face})<0.5$, objects with $P(\mathrm{face})>0.5$), upright $\rightarrow$ inverted.}
  \label{fig:behaviour_positions}
\end{figure}

A similar change in confidence could have quite different consequences for accuracy depending on the stimuli (Figure~\ref{fig:behaviour_positions}, Table~\ref{tab:dealigned_classification}). All greyscale faces remained on the correct side of the decision boundary when inverted. De-aligned Mooney faces were already closer to the boundary when upright than were the original Mooney faces. Inversion reduced the log-odds of a face response by a similar amount in both sets, yet accuracy fell from 84.5\% to 64.9\% for de-aligned Mooney faces and from 98.4\% to 94.4\% for the original faces.

\paragraph{Controlling for category asymmetry.}\label{sec:detection_behaviour}
In the categorisation task, ``object'' might serve as a default response when the model is uncertain. If inversion simply made images harder to categorise, this default would lower $P(\mathrm{correct})$ for faces while costing objects little, producing an FIE without any face-specific processing. We therefore ran a detection task in which we asked the same yes/no question about each category in turn. Each of 500 source images, 100 from each of five categories (faces, cars, houses, chairs and TVs), was presented with five prompts of the form ``Is there a \textit{X} in this image?'', with \textit{X} = FACE, CAR, HOUSE, CHAIR or TV (Materials and Methods, \textit{Detection task}). Chairs failed the prespecified manipulation check for Mooney stimuli (upright Mooney AUROC $0.73$, below $0.75$), leaving cars, houses and TVs as the object categories. Face detection was near ceiling (mean $P(\mathrm{yes})$ for Mooney faces $0.98$ upright and $0.92$ inverted), so inversion costs were measured in log-odds of $P(\mathrm{yes})$.

Inversion impaired the detection of Mooney faces more than that of the average object category (FIE $=0.75$ log-odds, 95\% CI $[0.52, 0.99]$, $p<.001$; Table~\ref{tab:detection_cost_decomposition}). The costs were small for houses and TVs (0.24 and 0.45 log-odds) and considerably larger for both faces (1.57 $[1.40, 1.74]$) and cars (1.76 $[1.38, 2.13]$). An exploratory comparison left the size and direction of the difference between cars and faces uncertain (cars minus faces, 0.20 $[-0.22, 0.62]$).

Using the same three object categories, the greyscale FIE was smaller ($0.27$ log-odds, 95\% CI $[0.11, 0.42]$, $p<.001$), and it was not reliable once chairs, which were readily detected in greyscale (AUROC $0.90$), were included ($0.15$, $[-0.02, 0.31]$, $p=.085$). The greyscale inversion costs for chairs and TVs also exceeded that for faces.

The Mooney FIE was similar when we also accounted for responses to images in which the named category was absent (0.83 log-odds, 95\% CI $[0.60, 1.07]$, $p<.001$).

The disproportionate cost of inversion for Mooney faces was thus apparent both when we varied the size and position of the images and when we asked the model to detect each category separately.

\section*{Is the face inversion effect reflected in the model's internal representations?}

The behavioural results show that inversion disproportionately impairs PaliGemma's classification of Mooney faces. We next asked whether inversion also affects the model's internal representation of these images, and at which stages of processing. We first test whether inversion is more costly for face representations than for object representations: that is, whether faces are displaced further from the face end of the face--object axis than objects are displaced from the object end. We then repeat the analysis in the detection task, compare greyscale with Mooney stimuli, and finally test whether the effect depends on the alignment of the faces.

\begin{figure*}[t]
  \centering
  \includegraphics[width=0.8\linewidth]{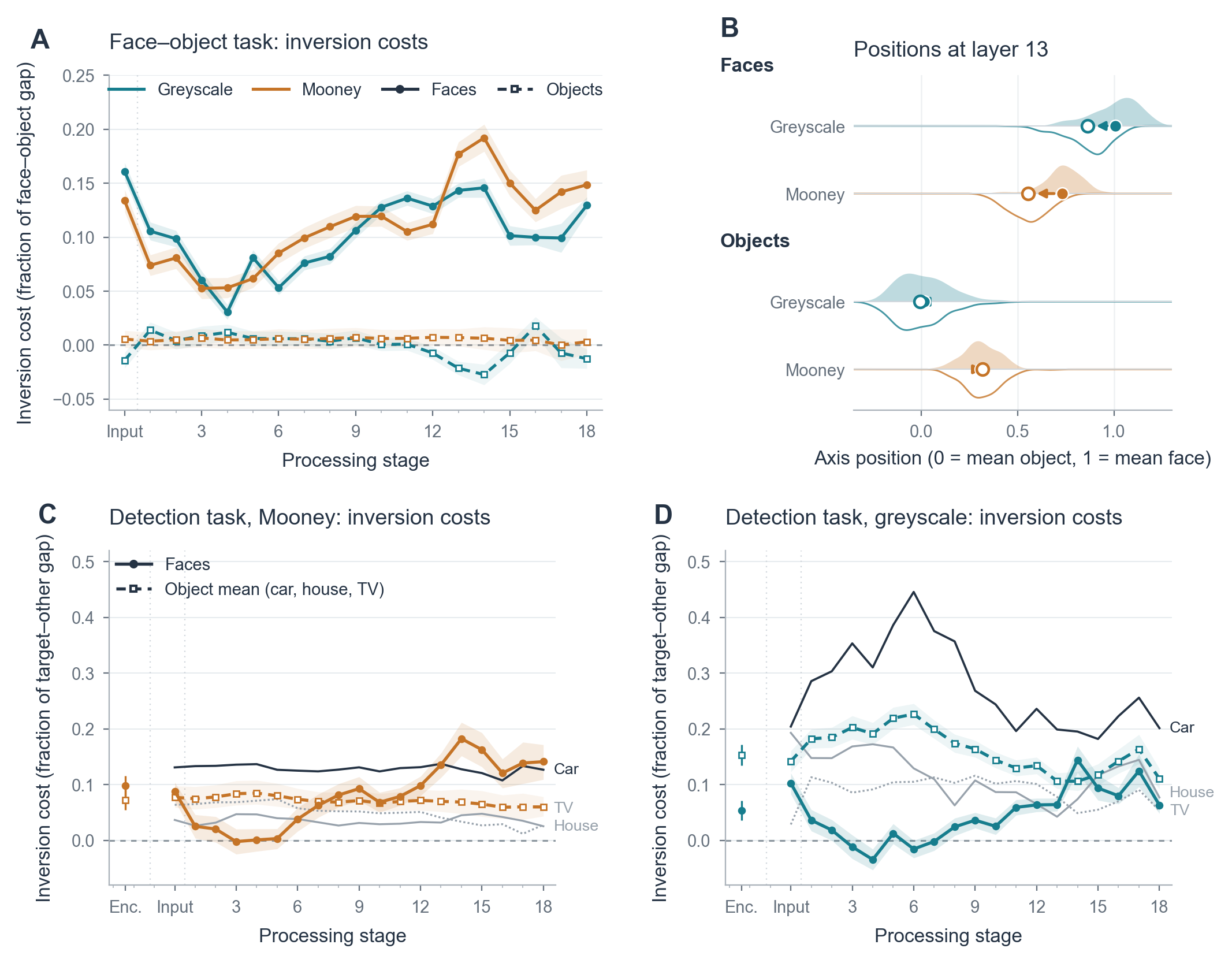}
  \caption{\textbf{Effects of inversion on representations in the face--object and detection tasks.} (A) Inversion costs at each stage for greyscale (teal) and Mooney (amber) faces (solid) and objects (dashed), as fractions of the face--object gap (Materials and Methods); the representational FIE is the difference between the face and object curves. (B) Positions of held-out images at layer 13, upright above each line and inverted below it; arrows join the means. (C, D) Inversion costs in the detection task for Mooney (C) and greyscale (D) stimuli, on each prompt's own axis (Materials and Methods, \textit{Representations in the detection task}): faces (solid), the mean of car, house and TV (dashed) and each object category (thin lines). These costs are fractions of a different gap from those in A, so the two rows are not directly comparable. Enc., vision-encoder output. Shading and error bars show unadjusted 95\% confidence intervals.}
  \label{fig:fie_across_layers}
\end{figure*}

\paragraph{Measuring the representational FIE.}
We quantified the representational FIE in the same way as its behavioural counterpart, with the axis position, $a_{\ell}$, taking the place of $P(\mathrm{face})$. For each source image in the held-out analysis set, we computed the change in $a_{\ell}$ from upright to inverted presentation at each stage. Just as $P(\mathrm{correct})$ is $P(\mathrm{face})$ for faces and $1-P(\mathrm{face})$ for objects, we reversed the sign for object representations, so that positive values indicate movement towards the wrong end of the face--object axis for both categories. Writing $F$ and $O$ for faces and objects, and $U$ and $I$ for upright and inverted presentation, and omitting layer subscripts for clarity, the \textit{inversion cost} for faces is $C_F=\overline{a_{F,U}-a_{F,I}}$, the mean shift of faces away from the face end of the axis, and for objects it is $C_O=\overline{a_{O,I}-a_{O,U}}$, the mean shift of objects towards it. The
representational FIE is the difference between the two, $C_F-C_O$, with positive values indicating that inversion displaced faces further than objects.

\paragraph{Inversion costs on the face--object axis.}
Across all 19 stages, inversion shifted face representations towards the object end of the axis, by 3--16\% of the face--object gap for greyscale faces and 5--19\% for Mooney faces (Figure~\ref{fig:fie_across_layers}A; Table~\ref{tab:representational_category_costs}). By contrast, inversion had little effect on the position of objects along this axis. Their mean cost never exceeded 3\% of the gap in either direction, and for Mooney objects the confidence interval included zero at every stage. The representational FIE was accordingly reliable at every stage for both image types (Table~\ref{tab:representational_fie_by_layer}; all Bonferroni-adjusted $p\leq.005$). Its effect size (Cohen's $d$) was largest at layer 13 for both greyscale ($\Delta=0.165$, $d=3.22$) and Mooney stimuli ($\Delta=0.170$, $d=2.14$). This is also the layer at which the model's representations best discriminated between held-out upright faces and objects (Table~\ref{tab:face_axis_separation}). Figure~\ref{fig:fie_across_layers}B shows the representational FIE at this layer across individual images, with the distribution of both greyscale and Mooney face positions shifting towards the object end of the axis, while the distributions of object positions remain almost unchanged.

\paragraph{Against specific object categories.}\label{sec:detection_representation}
Inverting a car might make it less readily recognisable as a car while leaving little doubt that it is an object. Would we still find a disproportionate cost for faces if we measured how far inversion moved each object away from its own category? For each detection prompt we fitted a separate axis at each stage, running from the mean representation of the other four categories to that of the named category. We compared the cost for faces with the mean cost for cars, houses and TVs (Figure~\ref{fig:fie_across_layers}C--D, Table~\ref{tab:detection_representation}).

For faces, the inversion cost followed a similar course across the 19 language model stages in the two tasks (Mooney $r=.96$, greyscale $r=.75$). The largest change was in the object costs. At layer 13, for example, inversion displaced Mooney cars by 0.137 of the gap between cars and other images, close to the corresponding displacement of 0.135 for Mooney faces. For greyscale images the displacement was considerably greater for cars than for faces (0.199 and 0.064).

At layer 13, our planned comparison in the language model, the cost for Mooney faces still exceeded the average for the three object categories (FIE $=0.065$, 95\% CI $[0.036, 0.092]$). At the output of the vision encoder the difference was inconclusive (0.026 $[-0.002, 0.050]$). For greyscale stimuli the effect was reversed both at layer 13 ($-0.042$ $[-0.060, -0.024]$) and at the encoder output ($-0.099$ $[-0.125, -0.073]$).

In an exploratory analysis across all stages, the Mooney FIE was positive at layers 13--18, reversed at layers 1--5 and unreliable elsewhere after Bonferroni correction. For greyscale images it was reversed at most stages and reliably positive at none.

\paragraph{Mooney amplification.}
In the categorisation task the difference between the Mooney and greyscale representational FIEs changed sign across stages (Figure~\ref{fig:fie_across_layers}A, Table~\ref{tab:mooney_amplification}). In the detection task the Mooney FIE was larger throughout. This difference survived Bonferroni correction at every site except the input to the language model. The large inversion costs for greyscale objects, particularly cars, contributed substantially to this pattern. For faces themselves, the difference between image types was less striking than in behaviour. At layer 13 in the categorisation task, for example, inversion moved greyscale and Mooney faces by 14\% and 18\% of the face--object gap respectively.

\paragraph{Controlling for face alignment.}\label{sec:dealigned}
To test whether the representational FIE depended on the alignment of the faces in the original stimulus set, we refitted the face direction on the calibration half of the de-aligned stimuli used in the behavioural control, and repeated the representational analysis. Inversion still moved face representations towards the objects at every stage, by 6--22\% of the held-out upright greyscale face--object gap for greyscale faces and by 7--17\% for Mooney faces, and the representational FIE survived Bonferroni correction at all 19 stages for both image types.

Inversion thus displaced face representations at every stage in the categorisation task. Whether this displacement was unusually large for faces depended on whether we treated objects as a single category or considered individual object categories separately.

\begin{figure*}[ht]
  \centering
  \includegraphics[width=0.8\linewidth]{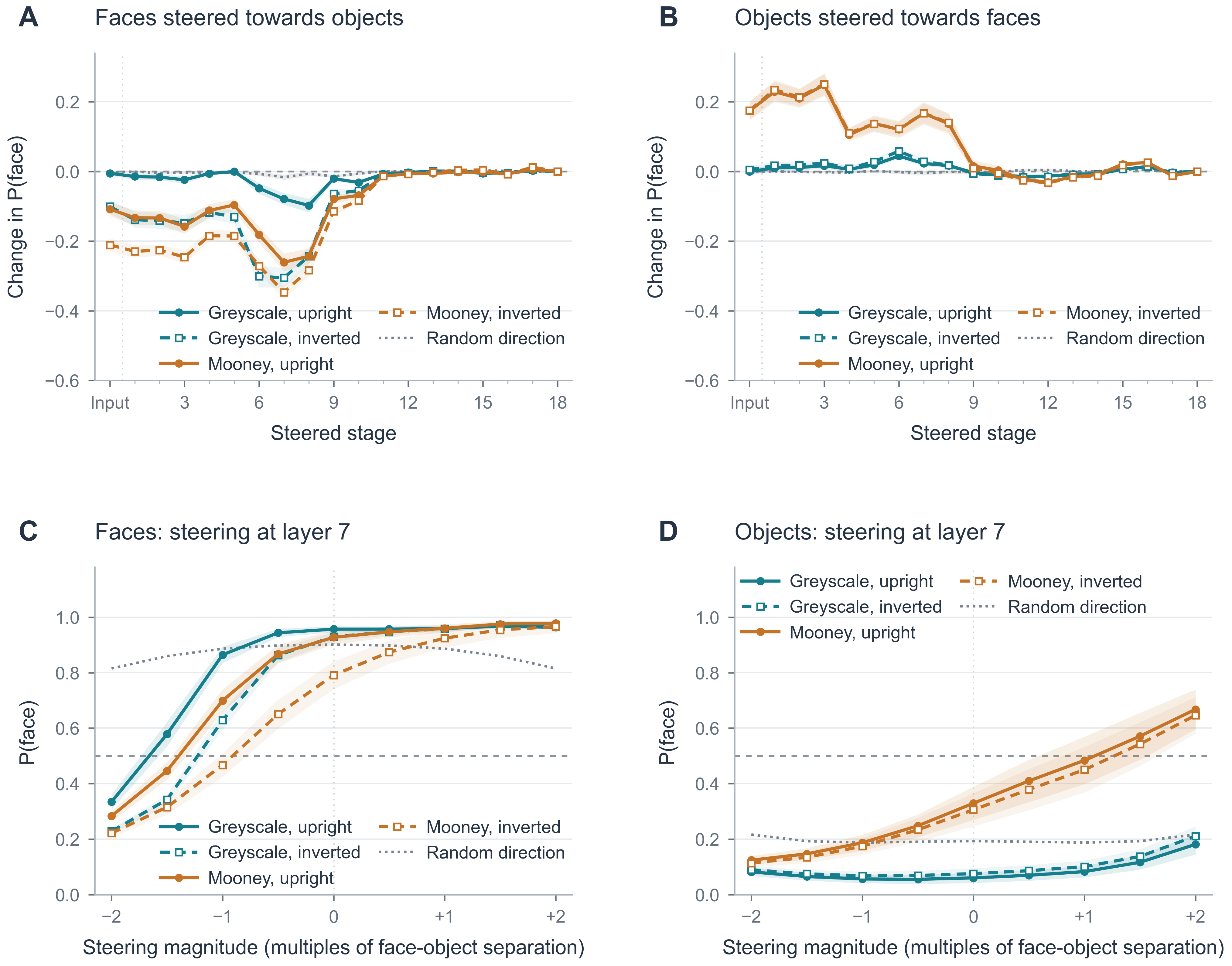}
  \caption{\textbf{Steering image-token activations along the face direction changes the model's responses.} (A, B) Change in $P(\mathrm{face})$ when faces were steered towards the object end of the face--object axis (A), or objects towards the face end (B), at each stage ($1\times$ magnitude). Solid curves denote upright stimuli; dashed curves inverted. Dotted grey lines show steering of the same magnitude along a random direction. (C, D) $P(\mathrm{face})$ for faces (C) and objects (D) as a function of steering magnitude at stage 7. Negative values steer towards the object end of the axis and positive values towards the face end. The dashed horizontal line marks $P(\mathrm{face})=0.5$. In C and D the same random-direction control is plotted at both signs of each magnitude, averaged across conditions. Shading shows unadjusted 95\% confidence intervals.}
  \label{fig:steering_summary}
\end{figure*}

\section*{Do inversion effects depend solely on configural information?}

An eye or a mouth is itself orientation-specific. How much of the inversion effect would remain if we disrupted the arrangement of the features while leaving their orientation unchanged? We divided each greyscale image into a $4\times4$ grid and randomly rearranged the tiles (Figure~\ref{fig:stimuli_scrambled}). An eye, for example, may still be recognisable within a tile even when it is in quite the wrong place. We then made Mooney versions of the scrambled images. Here the identity of a patch of light or shadow may be much harder to discern once it is removed from its usual surroundings.

\paragraph{Effect of scrambling on behaviour.}
The model correctly categorised every upright scrambled greyscale face, but only 26.7\% of upright scrambled Mooney faces (Table~\ref{tab:scrambled_behaviour_costs}). For upright scrambled greyscale images, mean $P(\mathrm{face})$ was 0.951 for faces and 0.072 for objects. Even for upright scrambled Mooney images, it remained higher for faces than for objects (0.411 and 0.239), although the model categorised most images in both groups as objects.

\begin{table}[h]
\centering
\caption{Classification accuracy, inversion costs and FIE for intact and scrambled stimuli.}
\label{tab:scrambled_behaviour_costs}
\begingroup
\small
\setlength{\tabcolsep}{2pt}
\begin{tabular}{@{}lrrrrr@{}}
\toprule
& \multicolumn{2}{c}{Accuracy (\%)} & \multicolumn{2}{c}{Inversion cost} & \\
\cmidrule(lr){2-3}\cmidrule(lr){4-5}
& Faces & Objects & Faces & Objects & FIE [95\% CI] \\
\midrule
\multicolumn{6}{@{}l}{\textit{Intact}} \\
Greyscale & 100.0 & 100.0 & $0.71$ & $0.25$ & $0.46\;[0.33,\,0.58]$ \\
Mooney & 98.4 & 80.3 & $1.19$ & $-0.02$ & $1.21\;[1.06,\,1.37]$ \\
M $-$ G & & & & & $0.76\;[0.57,\,0.94]$ \\
\addlinespace
\multicolumn{6}{@{}l}{\textit{Scrambled}} \\
Greyscale & 100.0 & 99.6 & $0.47$ & $0.26$ & $0.21\;[0.09,\,0.33]$ \\
Mooney & 26.7 & 98.8 & $0.14$ & $0.01$ & $0.13\;[0.02,\,0.24]$ \\
M $-$ G & & & & & $-0.08\;[-0.25,\,0.09]$ \\
\bottomrule
\end{tabular}
\endgroup
\par\vspace{0.4em}
\begin{minipage}{\linewidth}
\footnotesize\raggedright
\textit{Note.} Accuracy is for upright held-out stimuli. Inversion cost is the mean reduction in the log-odds of $P(\mathrm{correct})$ from upright to inverted presentation, and the FIE is the face cost minus the object cost. M $-$ G (Mooney minus greyscale) gives the amplification of the FIE, computed within source image. Brackets give unadjusted 95\% Welch confidence intervals.
\end{minipage}
\end{table}

About half the behavioural FIE remained when we scrambled greyscale images (0.21 log-odds, $p<.001$, compared with 0.46 for intact images). For Mooney images the effect fell from 1.21 to 0.13 log-odds ($p=.02$ for the remaining effect).

Did scrambling reduce the FIE more for Mooney than for greyscale images? For intact images the Mooney FIE exceeded the greyscale FIE by 0.76 log-odds. For scrambled images the corresponding difference was $-0.08$ $[-0.25, 0.09]$. Comparing these differences directly, scrambling reduced the Mooney amplification by 0.84 log-odds (95\% CI $[0.59, 1.08]$, $t(451.33)=6.72$, $p<.001$). The same pattern held on the probability scale (reduction 0.092 $[0.056, 0.129]$, $p<.001$).

\paragraph{Effect of scrambling on representations.}
For scrambled greyscale images the representational FIE remained reliable from the input to layer 14 (Table~\ref{tab:scrambled_fie_by_layer}). It was small thereafter, with a reversal at layer 16 ($\Delta=-0.019$, adjusted $p=.015$). For scrambled Mooney images the effect was small throughout ($\Delta\leq0.023$) and survived correction only at layer 18.

At layer 13, for example, scrambling reduced the greyscale FIE from 0.165 to 0.065 of the face--object gap and the Mooney FIE from 0.170 to 0.012. The reduction was greater for Mooney images by 0.058 $[0.038, 0.077]$. In an exploratory comparison across stages, this difference survived Bonferroni correction at layers 4, 6--11, 13 and 14. Thus, even where the two image types showed similar inversion effects when intact, they could differ appreciably in how much of the effect remained after scrambling.

\section*{Does the model use the face--object axis to categorise faces?}

We have shown that the position of an image on the face--object axis tells us, with considerable accuracy, whether it depicts a face. Does the model itself use this information? We returned to the original categorisation task and asked whether, by moving the representation of a face towards the object end of the axis, we could induce the model to categorise it as an object. We then asked how far we had to move it, and whether this depended on which way up the face was presented.

\paragraph{Steering along the face direction.}
Recall that the mean upright greyscale face has a position of 1 on the axis and the mean object a position of 0. Steering by $-1\times$ therefore moves a face starting at 1 to the mean object position. To do this, we added the same vector to each of the 256 image tokens at a given stage, leaving the text tokens unchanged. We varied both the size and the direction of the shift, with positive values indicating steering towards faces and negative values towards objects. As a control, we shifted the activations by the same distance in a random direction orthogonal to the face--object axis, leaving the image's position on the axis unchanged.

\paragraph{Steering changes the model's responses.}
We first steered at each stage in turn, moving 50 faces towards the object end of the axis ($-1\times$) and 50 objects towards the face end ($+1\times$), with each image presented in four versions (upright or inverted, greyscale or Mooney). We found that steering shifted the model's responses in the predicted direction (Fig.~\ref{fig:steering_summary}A,B; Table~\ref{tab:steering_layer_sweep}). The steering effect on faces, averaged across the four versions, was largest at stage 7, where $P(\mathrm{face})$ fell by 0.248 (95\% CI $[0.238, 0.258]$). The average steering effect on objects was largest at stage 3, where $P(\mathrm{face})$ rose by 0.135 $[0.121, 0.149]$. Shifting the activations by the same distance in a random direction had almost no effect at any stage, the largest change being 0.017.

Next, focusing on stage 7, the stage with the largest steering effect for faces, we varied the steering magnitude using a separate set of 50 faces and 50 objects (Fig.~\ref{fig:steering_summary}C--D; Table~\ref{tab:steering_dose_response}). For faces, $P(\mathrm{face})$ fell monotonically as the representation was moved towards the object end of the axis, from 0.901 in the unsteered model to 0.665 at $-1\times$ and 0.267 at $-2\times$, averaged across the four versions. By $-2\times$, the mean for each of the four versions had fallen below the decision boundary ($P(\mathrm{face})=0.5$), whereas a random shift of the same magnitude reduced $P(\mathrm{face})$ only to 0.815. Steering in the opposite direction had the complementary effect, with all four versions close to ceiling by $+1\times$. This included inverted Mooney faces, which the unsteered model recognised least reliably ($P(\mathrm{face}) = 0.791$) and which reached 0.924.

For objects, $P(\mathrm{face})$ rose from 0.193 to 0.279 at $+1\times$ and 0.426 at $+2\times$, compared with 0.216 for the largest random shift; only Mooney objects crossed the decision boundary.

\paragraph{When does the model use information from the image?}
Steering had its largest effects in the first half of the language model. Its effect on faces peaked at stage 7 and fell sharply at stages 9 and 10. From stage 11 onwards, the mean change in $P(\mathrm{face})$ for each category, averaged across all four conditions, was less than 0.025 in either direction. Some of these small changes still differed reliably from those produced by steering in a random direction (Table~\ref{tab:steering_layer_sweep}).

As the model generates its answer from the text tokens, once these have acquired enough information from the image tokens to answer the question, subsequent changes to the image tokens may make little difference. We therefore asked how long the text tokens needed access to the image. In an attention knockout experiment, we prevented the text tokens from attending to the image tokens from a given layer onwards (Fig.~\ref{fig:attention_knockout}; Table~\ref{tab:attention_knockout}). When we blocked attention from layer 1, the model assigned $P(\mathrm{face})=0.470$ to every image, suggesting a slight preference for the ``object'' response in the absence of visual information. Blocking attention from any of layers 1--5 led the model to categorise every face as an object.

With attention blocked from layer 8 onwards, the model correctly categorised all 200 face presentations, but miscategorised 28 of the 200 object presentations as faces. With attention intact throughout, it made 15 such errors. Thus, access to the image through layer 7 was sufficient for the model to recognise all the faces in this sample, though later access to the image still influenced its answers.

\paragraph{How much less steering does an inverted face require?}
Consider an upright face and the same face inverted. If the model's response depended solely on position along the axis, moving the upright face to the position of the inverted face should produce the same response. From then on, the two should require exactly the same amount of further steering to be categorised as objects.

For each face we therefore measured its position at stage 7 and estimated how far we had to steer it towards objects for $P(\mathrm{face})$ to reach 0.5 (Table~\ref{tab:steering_shift}). Both distances are expressed in units of the face--object gap. Four upright greyscale faces did not reach 0.5 even at $-2\times$ and were omitted from the paired comparisons of these distances involving that condition.

Inverting a Mooney face moved it, on average, 0.10 units towards objects. If position alone determined the response, the inverted face should therefore have required 0.10 units less steering than the upright face. It required 0.54 units less (95\% CI $[0.41, 0.68]$). Much the same was true of greyscale faces, for which a displacement of 0.07 units was accompanied by a reduction of 0.41 $[0.34, 0.48]$ in the steering required. In both cases, then, the difference in starting position was only about a fifth of the difference in steering required.

Starting position was more informative when we compared the two upright versions of a face. Upright Mooney faces started 0.17 $[0.12, 0.21]$ units nearer the object end than upright greyscale faces and required 0.27 $[0.16, 0.38]$ units less steering.

\paragraph{Upright greyscale faces resist steering.}
For these same faces, inversion reduced the log-odds of a face response by twice as much for Mooney as for greyscale images (1.29 compared with 0.64, a difference of 0.65 $[0.26, 1.04]$). Yet we found no reliable difference between the two in how much inversion reduced the steering required to change the response (paired difference 0.11 $[-0.04, 0.26]$). How can these findings be reconciled?

Figure~\ref{fig:steering_summary}C suggests one possibility. Starting at zero and following the curves towards the left, we see that the model's response to upright greyscale faces barely changes at first. Its response to upright Mooney faces begins to change almost immediately. To quantify this difference in \textit{sensitivity}, we measured the fall in the log-odds of a face response over the first half unit of steering towards objects (Table~\ref{tab:steering_shift}).

For upright greyscale faces the fall was just 0.24 $[0.19, 0.30]$, compared with 0.77 for upright Mooney faces (difference 0.53 $[0.45, 0.61]$). Inverting greyscale faces more than tripled their sensitivity, bringing it to 0.78 (increase 0.54 $[0.47, 0.61]$). Inverting Mooney faces, which were already sensitive when upright, increased it only slightly, to 0.89 (increase 0.11 $[0.02, 0.21]$).

Thus, what distinguished upright greyscale faces was how little the model's response changed when we first moved them towards objects. This may help explain why inversion had a relatively small effect on the model's confidence for these faces, even though it brought them appreciably closer to a change in categorisation. For objects, the responses to steering were almost identical in the two orientations (Table~\ref{tab:steering_dose_response}).

\section*{Discussion}

We asked whether a general-purpose vision--language model shows a behavioural signature of the holistic processing that characterises human face expertise. PaliGemma showed a face inversion effect most clearly for Mooney images, in which the individual features are difficult to recognise in isolation \citep{mooney1957age, mckone2004isolating, canas2020stimulus}. The effect survived changes in the size and position of the images. For greyscale photographs it was smaller and depended on the stimulus set and the choice of comparison categories. Previous work has demonstrated inversion effects in networks trained to recognise faces \citep{tian2022face, dobs2023behavioral, yovel2023deep}. Here the effect arose in a model trained on general image--text data \citep{beyer2024paligemma}.

The model still categorised every upright greyscale face correctly after scrambling, whereas it struggled to recognise even upright Mooney faces once they were scrambled. On the log-odds scale, about half the inversion effect remained for greyscale images and only a tenth for Mooney images. This greater dependence on the arrangement of the parts when the parts themselves are difficult to identify is consistent with a contribution of holistic processing \citep{tanaka1993parts, young1987configurational, farah1998special, maurer2002many}.

How much of the apparent disadvantage for inverted faces might we have built into the task? A model that calls anything it fails to recognise an ``object'' will make more errors on inverted faces even if inversion makes faces and objects equally difficult to recognise. When we asked instead whether a particular category was present, the correct answer was ``yes'' for a face shown under the face prompt, just as it was for a car shown under the car prompt. Inversion still impaired the detection of Mooney faces more than it impaired the detection of the other categories on average. The effect was much the same when we also took account of the model's tendency to report seeing a face, or another named object, in images where it was absent.

An inverted car may still be readily identified as an object, yet be considerably harder to identify as a car. The original task would have missed this distinction. We found similarly large inversion costs for Mooney cars and faces, with much smaller costs for houses and TVs. In people, large inversion effects have been reported for categories with which observers have particular expertise \citep{diamond1986faces}, and a car inversion effect has been observed in a neural network trained to discriminate cars \citep{dobs2023behavioral}. We do not know how much experience PaliGemma has had of cars, or how far the effect depends on their having a characteristic upright orientation. One question raised by this finding is whether disrupting the arrangement of the parts of a car would reduce the inversion effect as it did for faces.

Much the same distinction emerged in the model's internal representations. The effect of inversion on faces followed a similar course through the layers of the model in the two tasks. What differed was the effect on objects. Inversion scarcely altered the position of an object on the face--object axis, but could move it appreciably away from other members of its own category. At layer 13, for example, the relative displacements of Mooney cars and faces along their respective axes were similar. Only in the later layers did the displacement for Mooney faces reliably exceed the average for the object categories.

Where in the model would we expect a change in the representation of a face to have the greatest influence on its answer? Judging by the size of the standardised inversion effect in the categorisation task, we might have chosen layer 13. In fact, moving the representation along the face--object axis had its greatest effect at layer 7. By the end of layer 7 the text tokens had already acquired enough information for the model to categorise every face in the attention knockout experiment correctly, although it still mistook some objects for faces.

Moving a face far enough along this axis could induce the model to call it an object. Might inversion impair categorisation simply by moving the face a little way in the same direction? If so, once we had moved an upright face to the position of its inverted counterpart, the two should have been equally easy to steer towards an object response. On average, we still had considerably further to move the upright face. The position of the image tokens on this axis at layer 7 could therefore explain only part of the effect of inversion.

Upright greyscale faces were striking in a further respect. We could move them some distance towards objects with scarcely any change in the model's confidence that it was looking at a face. Either turning the face upside down or converting it to a Mooney face largely removed this resistance to steering. What makes the response so stable when both the individual features and their familiar upright arrangement are available remains an open question.

If these signatures of face expertise can arise in a model with no inbuilt preference for faces, what might such a preference contribute to the development of face expertise in infancy? On an interactive account, an infant's early preference for faces helps shape the experience from which specialisation develops \citep{johnson2015two, powell2018social}. In one respect, the people who took the photographs on which PaliGemma was trained may already have done some of this work for the model. In choosing whom to photograph and how to frame the picture, they often placed an upright face in clear view.

There is also the question of how much experience is needed. The faces in an infant's visual experience belong to very few individuals \citep{jayaraman2015faces}, and adults are estimated to know around 5,000 faces \citep{jenkins2018many}. Although they will undoubtedly have encountered many more, the number of different faces they have seen is likely to be small compared with the number encountered by a model trained on billions of images from the web. These images are also paired with text that may often identify their content as a face or a person. An early bias to orient towards faces, for which there is good evidence in newborns \citep{johnson1991newborns, valenza1996face}, may allow infants to acquire face expertise from far fewer examples and with much less explicit supervision.

There are limits to what we can infer about holistic processing from these experiments. We made the Mooney images after scrambling, so the rearrangement could also change which parts of an individual feature fell above the threshold. Moreover, the low accuracy for upright scrambled Mooney faces limited how much further accuracy could fall on inversion. We measured changes in response probability even when the answer stayed the same, but we cannot isolate the contribution of configuration from that of the remaining local cues. Nor can these experiments establish whether people and the model integrate facial information in the same way.

The faces were aligned photographs, whereas the objects varied more in appearance and viewpoint. De-alignment also altered the scale and background of the images, and we used aligned faces in both the detection and scrambling experiments. The small inversion effect that remained for scrambled greyscale faces may therefore be particular to this stimulus set. The experiments reported here asked whether an image depicted a face. They did not address the more difficult question of whose face it was, which is central to much of the human literature. It remains to be seen how closely the model's performance resembles that of people tested on the same images and how far these findings generalise to other models.

Although we measured the effect of inversion at the output of the vision encoder in the detection task, we intervened only in the language model. Examining the individual layers of the vision encoder could reveal where sensitivity to facial configuration first emerges. In addition, we summarised each image representation by averaging across its 256 tokens, discarding information about where face-like patterns occur within the image. Our steering interventions likewise shifted every image token equally. Analyses of individual tokens and the attention heads that transmit information between tokens could provide a more detailed account of the mechanisms underlying the model's face processing.

In summary, a model with no face-specific architecture acquired a sensitivity to the upright arrangement of facial features. This was most apparent for Mooney faces, for which the individual features offer few clues to the presence of a face. We could influence the model's answer by moving the representation of a face along a single axis, although its position on that axis explained only part of the effect of inversion. The large inversion cost for Mooney cars leaves open how much of this sensitivity is peculiar to faces. With vision--language models, we can vary visual experience in ways that would be difficult in infancy and ask which aspects of that experience give rise to these behavioural signatures.

\section*{Materials and Methods}

\paragraph{Model.}
We used PaliGemma-3B-mix-224 \citep{beyer2024paligemma}, which combines a SigLIP vision encoder (27 transformer layers, 1,152-dimensional) with the Gemma-2B language model (18 transformer layers, 2,048-dimensional). We ran the model in evaluation mode with half-precision weights using the \texttt{transformers} library (version 4.57.6). Each stimulus was converted to a three-channel image, resized to $224 \times 224$ pixels, and divided by the vision encoder into a $16 \times 16$ grid of $14 \times 14$ pixel patches. The encoder's 256 output tokens were mapped to the dimensionality of the language model by a single linear layer and placed before the text tokens of the prompt. During presentation of the image and prompt, each position could attend to every other position in this sequence. Stage 0 refers to the hidden states entering the first layer of the language model, and stages 1--18 to the outputs of its 18 layers. Stage 18 was recorded after the model's final normalisation layer. At each stage we averaged the hidden states of the 256 image tokens in single precision, excluding the text tokens.

\paragraph{Stimuli.}
Face stimuli were 5,000 images from the Flickr-Faces-HQ dataset \citep{karras2019style}, in which faces are aligned and centred. Object stimuli were 5,000 images from the Dollar Street dataset \citep{dollar2022}, comprising 100 randomly selected images from each of 50 categories of household objects and scenes. All images were converted to greyscale and resized to $256 \times 256$ pixels; object images that were not square were resized without preserving their aspect ratio. The FFHQ photographs were published on Flickr by their authors under Creative Commons licences (CC BY 2.0, CC BY-NC 2.0 or CC0 1.0), the Public Domain Mark, or as U.S. Government works, and the dataset is distributed by NVIDIA under CC BY-NC-SA 4.0 for non-commercial use. The Dollar Street images are distributed by Gapminder under CC BY 4.0. The example face in Figures~\ref{fig:stimuli_examples} and~\ref{fig:stimuli_scrambled} (FFHQ image 45404; Flickr photograph 29766758948 by Bill Liu) was published with a Public Domain Mark, and the example object (Dollar Street, Gapminder.org) is reproduced under CC BY 4.0.

Inverted stimuli were produced by flipping each image vertically, a reflection equivalent to a $180^{\circ}$ rotation followed by a left--right mirror. Mooney stimuli were produced by smoothing the greyscale image with a $13 \times 13$ pixel Gaussian kernel and thresholding it at the mean intensity of its central region (the middle 40\% of its height and width), yielding a two-tone image.

Scrambled stimuli were produced by dividing the greyscale image into a $4 \times 4$ grid of tiles and rearranging them in a random order drawn separately for each source image. Scrambled Mooney stimuli were produced by applying the Mooney transformation to the scrambled greyscale image, and inverted scrambled stimuli by flipping the scrambled image. Given that the tiles measure $64 \times 64$ pixels, their edges coincide with the boundaries of the model's image patches after resizing.

\paragraph{Sampling.}
We sampled 1,000 source images (502 faces and 498 objects) without replacement from the sorted list of 10,000 filenames using Python's \texttt{random.sample} (seed 42). For each we analysed eight versions, crossing image type (greyscale or Mooney), orientation (upright or inverted) and arrangement (intact or scrambled). We excluded a further eight geometrically warped versions of each image from all analyses reported here.

We shuffled the source images separately for faces and objects (NumPy \texttt{RandomState}, seed 42) and assigned half of each to a calibration set and half to an analysis set, giving 251 faces and 249 objects in each. All versions of a source image stayed together. At each stage we used only the upright, intact greyscale calibration images to estimate the face direction and to set the mean object and face positions to 0 and 1, respectively (Equations~\ref{eq:face_vector} and~\ref{eq:normalisation}). We used this same axis for the scrambled images. We estimated inversion effects on the held-out images. The comparison with a linear probe used both halves in cross-validation, as described below.

\paragraph{De-aligned stimuli.}
For the alignment control, each greyscale image of the 1,000 sampled source images was reduced to a random 45--80\% of its width and height (scale drawn uniformly, area interpolation, random seed 20261013) and placed at a uniformly random position on a $256 \times 256$ canvas filled with the image's mean luminance. Faces and objects were treated identically. Mooney stimuli were produced from the de-aligned greyscale image using the procedure described above, with the threshold computed after placement on the canvas. We generated the inverted versions by vertical reflection. We checked our implementation of the Mooney transformation on the original greyscale images and found agreement with 95--100\% of the original Mooney pixels. These stimuli were presented to the same model with the same prompt and response scoring, in a separate run (Apple M5 Pro, MPS backend, half precision). We checked agreement with the original CUDA run on all 4,000 intact images ($r=0.99998$ for $P(\mathrm{face})$). Analyses used the same calibration and held-out analysis sets as for the original stimuli.

We refitted the face direction at each stage using the de-aligned upright greyscale calibration images. We expressed displacements as a fraction of the face--object gap measured on the held-out upright greyscale images. De-alignment left each face centred within its own photograph, but changed the number of patches it occupied and the proportion of uniform background contributing to the Mooney threshold.

\paragraph{Detection task.}
To remove the asymmetry between a named category (``face'') and a catch-all response (``object''), we presented 500 source images under five prompts of the form ``Is there a \textit{X} in this image?'', with \textit{X} = FACE, CAR, HOUSE, CHAIR or TV. The images were 100 faces sampled at random from the Flickr-Faces-HQ images unused in the main experiment (seed 20261203), and all 100 images of each of four Dollar Street categories (cars, houses, armchairs and televisions), 43 of which were also source images in the main experiment. Each image was shown in its greyscale and Mooney versions, upright and inverted, under all five prompts (10,000 forward passes), with the same model, precision and preprocessing as in the main experiment. $P(\mathrm{yes})$ was the summed probability of the tokens ``yes'', ``Yes'' and ``YES'', normalised by the summed probability of these and ``no'', ``No'' and ``NO''; the mean combined probability of these six tokens ranged from 90.3\% to 90.9\% across prompts and conditions.

For each prompt we first asked how well the log-odds of $P(\mathrm{yes})$ distinguished the 100 upright Mooney images of the named category from the other 400. We required an area under the receiver operating characteristic curve (AUROC) of at least 0.75 for faces and at least two object categories. We used the same qualifying object categories for both image types and for the representational analyses. Chairs fell below criterion. They remained among the non-targets for the other prompts, and we also report the behavioural comparison with all four object categories included.

We used all 500 source images for the behavioural analyses. We bounded $P(\mathrm{yes})$ between $10^{-6}$ and $1-10^{-6}$ before taking log-odds. For each category we measured the mean fall in log-odds on inversion when the named category was present. The FIE was the cost for faces minus the unweighted mean cost for the qualifying object categories. We repeated the analysis after subtracting the mean log-odds of a positive response to non-targets from the mean for targets, separately for each prompt and orientation.

\paragraph{Representations in the detection task.}
Within each category we randomly assigned 50 source images to calibration and 50 to analysis, keeping the assignment fixed across prompts and conditions. For each prompt we averaged the 256 image tokens at the output of the vision encoder and at each of the 19 language model stages. At each stage we fitted an axis to the upright greyscale calibration images, assigning 0 to the mean projection of the 200 non-targets and 1 to that of the 50 targets. We measured the upright-minus-inverted change in position of the held-out targets under their own prompt and compared the face cost with the mean object cost as above. To compare the course of the face cost across tasks, we computed Pearson's $r$ across the 19 language model stages separately for each image type.

\paragraph{Inference in the detection task.}
Before collecting responses, we specified a single confirmatory test of whether inversion impaired detection of Mooney faces more than detection of the qualifying Mooney object categories on average. The comparison of targets with non-targets and the tests at the vision encoder output and language model layer 13 were secondary. Greyscale comparisons were descriptive.

We estimated confidence intervals and two-sided $p$-values by resampling source images within each category, keeping all versions of an image and responses to all prompts together. For the exploratory analyses across stages, we applied a Bonferroni correction across the 20 stages for each contrast. The accompanying repository includes the analysis plan and details of the bootstrap procedure.

\paragraph{Behavioural responses.}
We presented each image with the prompt ``Is this a FACE or OBJECT?'' and took the softmax of the next-token logits in single precision. We summed the probabilities of the tokens ``face'', ``Face'' and ``FACE'', and separately those of ``object'', ``Object'' and ``OBJECT'', and divided the first sum by their combined probability to obtain $P(\mathrm{face})$. Together these six tokens accounted for a mean of 66.9\% of the next-token probability across the 2,000 intact held-out images. We scored a face response if $P(\mathrm{face})>0.5$ and an object response otherwise. For faces, $P(\mathrm{correct})=P(\mathrm{face})$ and for objects, $P(\mathrm{correct})=1-P(\mathrm{face})$. We computed log-odds as $\log[p/(1-p)]$ for each image before averaging or taking differences. No clipping was required in the categorisation task.

\paragraph{Statistical analysis.}
The source image was the unit of analysis throughout. In the categorisation task, for each source image we computed the difference between its upright and inverted versions, and compared these differences between faces and objects using two-sided Welch $t$-tests. Amplification of the FIE for Mooney stimuli was tested in the same way, on the difference between each image's inversion cost in its Mooney and greyscale versions. To test whether scrambling reduced this amplification, we subtracted the Mooney minus greyscale difference for scrambled images from that for intact images within each source image, then compared faces with objects using the same Welch test. We did this for probabilities, log-odds and, in an exploratory analysis, positions on the face--object axis at each stage, reversing the sign of the position for objects.

Inversion costs within a category, and differences between the Mooney and greyscale costs of the same faces, were tested with two-sided one-sample $t$-tests. Cohen's $d$ was computed using the pooled standard deviation for comparisons between categories, and the standard deviation of the differences for one-sample tests. We applied a Bonferroni correction across the 19 stages separately for each contrast. Unless otherwise specified, we report unadjusted 95\% confidence intervals from the corresponding $t$ distributions. The detection task used the bootstrap procedure described above.

\paragraph{Linear probe.}
We compared two L2-regularised logistic regression classifiers ($C=1$, maximum 1,000 iterations) at each stage. Both used the same five folds, stratified by category and grouped by source image (random seed 42), across all 4,000 intact images. For the full classifier we standardised each of the 2,048 dimensions using the training fold means and standard deviations. For the one-dimensional classifier we estimated the face direction anew in each training set, using all four versions of each training image, and fitted the classifier to the unstandardised projections onto this direction. We evaluated both classifiers on the remaining fold and report the mean and standard deviation of accuracy across folds.

\paragraph{Activation steering.}
At stage $\ell$ we added $m(\mu_{F,\ell}-\mu_{O,\ell})\mathbf{d}_{\ell}$ to each image token, leaving the text tokens unchanged. Here $m$ is the signed steering magnitude in units of the upright greyscale calibration gap. Thus $m=-1$ moves the pooled representation one unit towards objects. We intervened at the input to the first layer for stage 0 and at the output of layer $\ell$ for stages 1--18. At stage 18 this was before final normalisation, whereas the recorded representation was taken afterwards. No further attention layer follows this intervention, so it cannot affect the response. For the control, we removed the component of a random Gaussian vector along the face direction and normalised the remainder to unit length before applying the same scaling.

The steering experiments used separate sets of source images sampled at random from the analysis set (random seed 42). In the first, the upright and inverted greyscale and Mooney versions of 50 face and 50 object images were steered at $+1\times$ and $-1\times$ along the face direction, and at $1\times$ along a random direction drawn separately for each stage, at each of the 19 stages. Changes in $P(\mathrm{face})$ relative to the unsteered response were averaged within source image, and the face and random directions were compared with two-sided paired $t$-tests, Bonferroni-corrected across stages. The stage at which steering along the face direction reduced $P(\mathrm{face})$ for faces most, relative to the random direction, was stage 7.

In the second experiment, the same four versions of a further 50 face and 50 object images were steered at this stage at nine magnitudes from $-2\times$ to $+2\times$ in steps of $0.5\times$, and along a random direction at the four positive magnitudes. We used the same random direction at all four magnitudes for a given stimulus.

For each face image and condition in this experiment, we also estimated the crossing point, the signed value of $m$ at which $P(\mathrm{face})$ first reached 0.5, scanning from $-2\times$ and interpolating linearly between tested magnitudes. We reversed the sign of this value to express the distance towards objects. We defined local sensitivity as the reduction in the log-odds of $P(\mathrm{face})$ from no steering to $-0.5\times$. Crossing points were compared between conditions, and with the same images' axis positions at the steered stage, using two-sided one-sample $t$-tests on per-image differences. Where a crossing could not be estimated, we omitted that source image from the relevant paired comparison of crossing points and from the corresponding comparison of starting positions. It still contributed to the estimates of confidence and sensitivity.

\paragraph{Attention knockout.}
To prevent the text tokens from reading the image tokens, we modified the attention mask so that no text-token position could attend to any image-token position, in a given layer and in all later layers. Attention among image tokens, among text tokens, and from image tokens to text tokens was unchanged. We repeated this with each of the 18 layers as the first blocked layer, for the four versions of 50 face and 50 object images from the analysis set that were not used in the steering experiments.

\paragraph{Object orientation.}
To check whether the weak effect of inversion on objects reflected objects without a clear upright orientation, we divided the 49 object categories in the analysis set into those whose members usually have one (armchairs, beds, bikes, cars, computers, freezers, homes, kitchen sinks, locks on front doors, ovens, power outlets, power switches, radios, refrigerators, sofas, stoves, televisions, wall clocks and wardrobes; 107 images) and the remainder (142 images). Inversion costs for greyscale objects were similar in the two groups, in the model's responses ($0.015$ and $0.013$) and along the face--object axis at the input stage ($-0.059$ and $-0.022$), stage 7 ($0.012$ and $0.018$) and stage 13 ($-0.076$ and $-0.044$).

\section*{Data and code availability}
The analysis code, stimulus identifiers and derived data for this study are available at \url{https://github.com/JonnyP1990/mooney-mech-interp}. The original photographs are available from \href{https://github.com/NVlabs/ffhq-dataset}{Flickr-Faces-HQ} \citep{karras2019style} and \href{https://www.gapminder.org/dollar-street/}{Dollar Street} \citep{dollar2022}.

\section*{Acknowledgements}
The authors acknowledge the support of \href{https://www.accenture.com}{Accenture} and Coefficient Giving to this research.

\section*{Use of generative AI}
We used AI coding assistants throughout the project to help write and run the code for the experiments and analyses. The first author wrote much of the first draft. We used generative AI during revision to give feedback on the argument, redraft passages and copy-edit the manuscript. All authors have reviewed the content of this paper and take full responsibility for it.

\bibliographystyle{IEEEtran}
\bibliography{main}

\clearpage
\onecolumn
\appendix

\section{Supplementary results}\label{app:results}
\renewcommand{\thetable}{A\arabic{table}}
\renewcommand{\thefigure}{A\arabic{figure}}
\renewcommand{\theHfigure}{supp.\arabic{figure}}
\renewcommand{\theHtable}{supp.\arabic{table}}
\setcounter{table}{0}
\setcounter{figure}{0}

\begin{figure}[ht]
    \centering
    \includegraphics[width=0.6\linewidth]{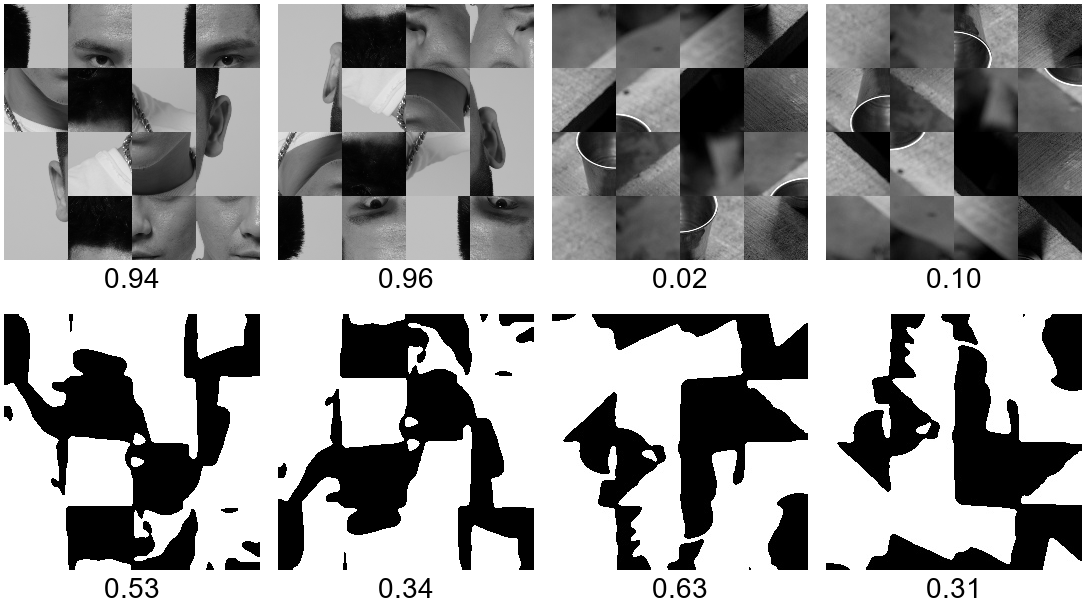}
    \caption{Example scrambled face and object stimuli alongside their inversion and Mooney transformations. These stimuli are the scrambled versions of those in Figure~\ref{fig:stimuli_examples}. Scrambling destroys global configuration and was achieved by dividing an image into a $4 \times 4$ grid of tiles, then randomly shuffling their positions. Numbers beneath each image give the model's $P(\mathrm{face})$. Without the global configuration, the Mooney images became ambiguous to the model: the scrambled Mooney face fell close to the decision boundary, and the scrambled Mooney cup was categorised as a face.}
    \label{fig:stimuli_scrambled}
\end{figure}

\begin{table}[htbp]
\centering
\caption{Cross-validated face--object decoding accuracy at each measured stage.}
\label{tab:face_object_decoding}
\begingroup
\small
\setlength{\tabcolsep}{10pt}
\begin{tabular}{@{}lrrr@{}}
\toprule
Stage & Full probe & 1-D axis & Gap \\
\midrule
0 & $97.9\pm0.4$ & $95.9\pm0.9$ & 1.97 \\
1 & $97.9\pm0.3$ & $94.9\pm0.6$ & 2.98 \\
2 & $97.7\pm0.3$ & $95.0\pm0.6$ & 2.65 \\
3 & $97.8\pm0.5$ & $95.0\pm0.5$ & 2.72 \\
4 & $97.9\pm0.1$ & $95.6\pm0.5$ & 2.25 \\
5 & $97.8\pm0.4$ & $95.9\pm0.8$ & 1.95 \\
6 & $97.9\pm0.2$ & $95.9\pm0.8$ & 1.97 \\
7 & $98.0\pm0.3$ & $95.9\pm0.7$ & 2.07 \\
8 & $97.7\pm0.3$ & $95.5\pm0.9$ & 2.25 \\
9 & $97.5\pm0.5$ & $95.6\pm0.9$ & 1.95 \\
10 & $97.5\pm0.5$ & $95.8\pm0.8$ & 1.75 \\
11 & $97.5\pm0.6$ & $95.9\pm0.8$ & 1.62 \\
12 & $97.6\pm0.5$ & $96.0\pm0.7$ & 1.60 \\
13 & $97.5\pm0.6$ & $95.8\pm1.0$ & 1.72 \\
14 & $97.5\pm0.5$ & $95.7\pm0.9$ & 1.82 \\
15 & $97.5\pm0.6$ & $95.5\pm1.2$ & 2.00 \\
16 & $97.5\pm0.6$ & $95.7\pm1.2$ & 1.75 \\
17 & $97.3\pm0.7$ & $95.2\pm1.3$ & 2.07 \\
18 & $97.0\pm0.5$ & $95.3\pm0.9$ & 1.75 \\
\midrule
Mean & $97.6$ & $95.6$ & 2.05 \\
\bottomrule
\end{tabular}
\endgroup
\par\vspace{0.4em}
\begin{minipage}{\linewidth}
\footnotesize\raggedright
\textit{Note.} Accuracy (\%) is mean $\pm$ SD over five folds. Full probe uses 2,048 dimensions; 1-D axis uses raw face projection, with its direction re-estimated within each training fold. Both use identical folds grouped by source image. Gap is full probe minus 1-D accuracy in percentage points, computed before rounding. All 4,000 unscrambled stimuli from 1,000 source images are used across both split halves. Chance is 50\%.
\end{minipage}
\end{table}

\begin{table*}[htbp]
\centering
\caption{Behavioural inversion costs for faces and objects, and the FIE, on the probability and log-odds scales.}
\label{tab:behavioural_cost_decomposition}
\begingroup
\footnotesize
\setlength{\tabcolsep}{3pt}
\begin{tabular}{@{}lrrrrrr@{}}
\toprule
& \multicolumn{3}{c}{$P(\mathrm{correct})$} & \multicolumn{3}{c}{Log-odds of $P(\mathrm{correct})$} \\
\cmidrule(lr){2-4} \cmidrule(lr){5-7}
Contrast & Face cost & Object cost & FIE & Face cost & Object cost & FIE \\
\midrule
Greyscale & $0.039$ & $0.014$ & $0.025$ & $0.71$ & $0.25$ & $0.46$ \\
 & {\scriptsize $[0.032, 0.046]$} & {\scriptsize $[0.007, 0.020]$} & {\scriptsize $[0.016, 0.035]$} & {\scriptsize $[0.61, 0.80]$} & {\scriptsize $[0.17, 0.33]$} & {\scriptsize $[0.33, 0.58]$} \\
\addlinespace
Mooney & $0.125$ & $-0.007$ & $0.132$ & $1.19$ & $-0.02$ & $1.21$ \\
 & {\scriptsize $[0.109, 0.142]$} & {\scriptsize $[-0.025, 0.012]$} & {\scriptsize $[0.107, 0.156]$} & {\scriptsize $[1.07, 1.32]$} & {\scriptsize $[-0.11, 0.07]$} & {\scriptsize $[1.06, 1.37]$} \\
\addlinespace
Mooney $-$ greyscale & $0.086$ & $-0.021$ & $0.107$ & $0.49$ & $-0.27$ & $0.76$ \\
 & {\scriptsize $[0.069, 0.104]$} & {\scriptsize $[-0.039, -0.002]$} & {\scriptsize $[0.081, 0.132]$} & {\scriptsize $[0.34, 0.64]$} & {\scriptsize $[-0.38, -0.15]$} & {\scriptsize $[0.57, 0.94]$} \\
\addlinespace
\bottomrule
\end{tabular}
\endgroup
\par\vspace{0.4em}
\begin{minipage}{\linewidth}
\footnotesize\raggedright
\textit{Note.} Values use 500 held-out source images (251 faces and 249 objects). All stimuli are unscrambled. Costs are mean upright-minus-inverted $P(\mathrm{correct})$ across source images, in probability (left) or log-odds (right) units; positive values indicate deterioration under inversion. The FIE is the face cost minus the object cost. The Mooney $-$ greyscale row gives the amplification of each measure, computed within source image; for the FIE this is the category $\times$ inversion $\times$ image-type interaction. Brackets give unadjusted two-sided 95\% confidence intervals: one-sample $t$ intervals across source images for face and object costs, and Welch intervals comparing faces with objects for the FIE.
\end{minipage}
\end{table*}

\begin{table}[htbp]
\centering
\caption{Classification accuracy and $P(\mathrm{face})$ for de-aligned stimuli.}
\label{tab:dealigned_classification}
\begingroup
\small
\setlength{\tabcolsep}{3pt}
\begin{tabular}{@{}lrr@{}}
\toprule
Category & Accuracy (\%) & $P(\mathrm{face})$ \\
& & Mean $\pm$ SD \\
\midrule
\multicolumn{3}{@{}l}{\textit{Greyscale: upright}} \\
Faces & 100.0 & $0.954 \pm 0.031$ \\
Objects & 100.0 & $0.076 \pm 0.078$ \\
\addlinespace
\multicolumn{3}{@{}l}{\textit{Greyscale: inverted}} \\
Faces & 100.0 & $0.933 \pm 0.051$ \\
Objects & 100.0 & $0.093 \pm 0.078$ \\
\addlinespace
\multicolumn{3}{@{}l}{\textit{Mooney: upright}} \\
Faces & 84.5 & $0.774 \pm 0.221$ \\
Objects & 90.0 & $0.266 \pm 0.165$ \\
\addlinespace
\multicolumn{3}{@{}l}{\textit{Mooney: inverted}} \\
Faces & 64.9 & $0.606 \pm 0.228$ \\
Objects & 92.0 & $0.267 \pm 0.174$ \\
\addlinespace
\bottomrule
\end{tabular}
\endgroup
\par\vspace{0.4em}
\begin{minipage}{\linewidth}
\footnotesize\raggedright
\textit{Note.} Values use de-aligned versions of the 500 held-out source images (251 faces and 249 objects); each greyscale image was reduced to 45--80\% of its size and placed at a random position on a background of its own mean luminance before the Mooney transformation and inversion. Layout and definitions as in Table~\ref{tab:behavioural_classification}.
\end{minipage}
\end{table}

\begin{table*}[htbp]
\centering
\caption{Behavioural inversion costs for de-aligned stimuli.}
\label{tab:dealigned_cost_decomposition}
\begingroup
\footnotesize
\setlength{\tabcolsep}{3pt}
\begin{tabular}{@{}lrrrrrr@{}}
\toprule
& \multicolumn{3}{c}{$P(\mathrm{correct})$} & \multicolumn{3}{c}{Log-odds of $P(\mathrm{correct})$} \\
\cmidrule(lr){2-4} \cmidrule(lr){5-7}
Contrast & Face cost & Object cost & FIE & Face cost & Object cost & FIE \\
\midrule
Greyscale & $0.021$ & $0.017$ & $0.003$ & $0.36$ & $0.34$ & $0.03$ \\
 & {\scriptsize $[0.015, 0.027]$} & {\scriptsize $[0.008, 0.026]$} & {\scriptsize $[-0.007, 0.014]$} & {\scriptsize $[0.27, 0.45]$} & {\scriptsize $[0.23, 0.44]$} & {\scriptsize $[-0.11, 0.16]$} \\
\addlinespace
Mooney & $0.168$ & $0.001$ & $0.167$ & $1.11$ & $0.01$ & $1.09$ \\
 & {\scriptsize $[0.141, 0.195]$} & {\scriptsize $[-0.019, 0.021]$} & {\scriptsize $[0.134, 0.201]$} & {\scriptsize $[0.95, 1.26]$} & {\scriptsize $[-0.09, 0.11]$} & {\scriptsize $[0.91, 1.28]$} \\
\addlinespace
Mooney $-$ greyscale & $0.148$ & $-0.016$ & $0.164$ & $0.74$ & $-0.32$ & $1.07$ \\
 & {\scriptsize $[0.121, 0.175]$} & {\scriptsize $[-0.038, 0.006]$} & {\scriptsize $[0.129, 0.199]$} & {\scriptsize $[0.57, 0.92]$} & {\scriptsize $[-0.47, -0.18]$} & {\scriptsize $[0.84, 1.29]$} \\
\addlinespace
\bottomrule
\end{tabular}
\endgroup
\par\vspace{0.4em}
\begin{minipage}{\linewidth}
\footnotesize\raggedright
\textit{Note.} Values use de-aligned versions of the 500 held-out source images (251 faces and 249 objects), in which each image was reduced in size and placed at a random position (Materials and Methods, \textit{De-aligned stimuli}). Layout as in Table~\ref{tab:behavioural_cost_decomposition}. Costs are mean upright-minus-inverted $P(\mathrm{correct})$ across source images, in probability (left) or log-odds (right) units; positive values indicate deterioration under inversion. The FIE is the face cost minus the object cost. The Mooney $-$ greyscale row gives the amplification of each measure, computed within source image; for the FIE this is the category $\times$ inversion $\times$ image-type interaction. Brackets give unadjusted two-sided 95\% confidence intervals: one-sample $t$ intervals across source images for face and object costs, and Welch intervals comparing faces with objects for the FIE.
\end{minipage}
\end{table*}

\begin{table*}[htbp]
\centering
\caption{Behavioural inversion costs in the category detection task (log-odds of $P(\mathrm{yes})$).}
\label{tab:detection_cost_decomposition}
\begingroup
\footnotesize
\setlength{\tabcolsep}{3pt}
\begin{tabular}{@{}lrrrrrrr@{}}
\toprule
& & \multicolumn{5}{c}{Object cost} & \\
\cmidrule(lr){3-7}
Contrast & Face cost & Car & House & Chair$^{\dagger}$ & TV & Mean & FIE \\
\midrule
Greyscale & $1.05$ & $0.59$ & $0.41$ & $1.26$ & $1.37$ & $0.79$ & $0.27$ \\
 & {\scriptsize $[0.96, 1.15]$} & {\scriptsize $[0.41, 0.77]$} & {\scriptsize $[0.23, 0.59]$} & {\scriptsize $[0.85, 1.69]$} & {\scriptsize $[1.12, 1.65]$} & {\scriptsize $[0.67, 0.91]$} & {\scriptsize $[0.11, 0.42]$} \\
\addlinespace
Mooney & $1.57$ & $1.76$ & $0.24$ & $0.39$ & $0.45$ & $0.82$ & $0.75$ \\
 & {\scriptsize $[1.40, 1.74]$} & {\scriptsize $[1.38, 2.13]$} & {\scriptsize $[0.08, 0.41]$} & {\scriptsize $[0.17, 0.62]$} & {\scriptsize $[0.23, 0.66]$} & {\scriptsize $[0.66, 0.97]$} & {\scriptsize $[0.52, 0.99]$} \\
\addlinespace
Mooney $-$ greyscale & $0.51$ & $1.18$ & $-0.17$ & $-0.87$ & $-0.92$ & $0.03$ & $0.48$ \\
 & {\scriptsize $[0.32, 0.70]$} & {\scriptsize $[0.72, 1.63]$} & {\scriptsize $[-0.42, 0.06]$} & {\scriptsize $[-1.32, -0.43]$} & {\scriptsize $[-1.29, -0.59]$} & {\scriptsize $[-0.18, 0.23]$} & {\scriptsize $[0.21, 0.78]$} \\
\addlinespace
\bottomrule
\end{tabular}
\endgroup
\par\vspace{0.4em}
\begin{minipage}{\linewidth}
\footnotesize\raggedright
\textit{Note.} Inversion costs are mean upright-minus-inverted log-odds of $P(\mathrm{yes})$ for each category's own images under its own prompt (``Is there a \textit{X} in this image?''); positive values indicate deterioration under inversion. The object mean and the FIE (face cost minus object mean) exclude chair$^{\dagger}$, which failed the manipulation check (upright Mooney chairs were not reliably distinguished from the other images under the CHAIR prompt: AUROC $0.73$, below the criterion of $0.75$); including it gives a Mooney FIE of $0.86$ $[0.65, 1.08]$. The Mooney $-$ greyscale row gives the amplification of each measure, computed within source image. Brackets give 95\% bootstrap confidence intervals. Stimuli and procedure are described in Materials and Methods (\textit{Detection task}).
\end{minipage}
\end{table*}

\begin{table*}[htbp]
\centering
\caption{Category-specific inversion costs along the face--object axis.}
\label{tab:representational_category_costs}
\begingroup
\footnotesize
\setlength{\tabcolsep}{3pt}
\begin{tabular}{@{}lcccc@{}}
\toprule
& \multicolumn{2}{c}{Greyscale} & \multicolumn{2}{c}{Mooney} \\
\cmidrule(lr){2-3}\cmidrule(l){4-5}
Stage & Faces & Objects & Faces & Objects \\
\midrule
0 (input) & $0.1610\;[0.1529,\,0.1690]$ & $-0.0141\;[-0.0213,\,-0.0069]$ & $0.1338\;[0.1234,\,0.1441]$ & $0.0056\;[-0.0023,\,0.0135]$ \\
1 & $0.1056\;[0.0972,\,0.1139]$ & $0.0140\;[0.0067,\,0.0212]$ & $0.0739\;[0.0643,\,0.0836]$ & $0.0036\;[-0.0046,\,0.0118]$ \\
2 & $0.0985\;[0.0910,\,0.1061]$ & $0.0041\;[-0.0037,\,0.0120]$ & $0.0808\;[0.0708,\,0.0907]$ & $0.0049\;[-0.0032,\,0.0130]$ \\
3 & $0.0604\;[0.0522,\,0.0686]$ & $0.0087\;[-1.0\times10^{-5},\,0.0174]$ & $0.0526\;[0.0429,\,0.0622]$ & $0.0066\;[-0.0020,\,0.0151]$ \\
4 & $0.0306\;[0.0237,\,0.0375]$ & $0.0118\;[0.0044,\,0.0192]$ & $0.0531\;[0.0437,\,0.0625]$ & $0.0048\;[-0.0035,\,0.0130]$ \\
5 & $0.0810\;[0.0740,\,0.0881]$ & $0.0062\;[-0.0004,\,0.0128]$ & $0.0616\;[0.0533,\,0.0699]$ & $0.0050\;[-0.0031,\,0.0132]$ \\
6 & $0.0532\;[0.0467,\,0.0596]$ & $0.0060\;[-0.0008,\,0.0128]$ & $0.0852\;[0.0758,\,0.0946]$ & $0.0059\;[-0.0033,\,0.0150]$ \\
7 & $0.0761\;[0.0695,\,0.0826]$ & $0.0059\;[-0.0004,\,0.0123]$ & $0.0994\;[0.0897,\,0.1090]$ & $0.0054\;[-0.0033,\,0.0142]$ \\
8 & $0.0823\;[0.0752,\,0.0894]$ & $0.0036\;[-0.0036,\,0.0108]$ & $0.1097\;[0.0996,\,0.1198]$ & $0.0062\;[-0.0031,\,0.0154]$ \\
9 & $0.1064\;[0.0992,\,0.1136]$ & $0.0067\;[-0.0003,\,0.0138]$ & $0.1193\;[0.1092,\,0.1293]$ & $0.0071\;[-0.0019,\,0.0161]$ \\
10 & $0.1277\;[0.1210,\,0.1344]$ & $0.0006\;[-0.0053,\,0.0065]$ & $0.1194\;[0.1100,\,0.1287]$ & $0.0061\;[-0.0022,\,0.0144]$ \\
11 & $0.1362\;[0.1294,\,0.1429]$ & $0.0008\;[-0.0049,\,0.0065]$ & $0.1052\;[0.0970,\,0.1134]$ & $0.0063\;[-0.0018,\,0.0144]$ \\
12 & $0.1288\;[0.1217,\,0.1358]$ & $-0.0074\;[-0.0133,\,-0.0014]$ & $0.1119\;[0.1032,\,0.1207]$ & $0.0072\;[-0.0007,\,0.0152]$ \\
13 & $0.1433\;[0.1368,\,0.1498]$ & $-0.0214\;[-0.0276,\,-0.0152]$ & $0.1768\;[0.1654,\,0.1882]$ & $0.0070\;[-0.0010,\,0.0150]$ \\
14 & $0.1457\;[0.1368,\,0.1546]$ & $-0.0273\;[-0.0368,\,-0.0178]$ & $0.1920\;[0.1794,\,0.2045]$ & $0.0064\;[-0.0041,\,0.0168]$ \\
15 & $0.1014\;[0.0924,\,0.1105]$ & $-0.0071\;[-0.0171,\,0.0028]$ & $0.1502\;[0.1381,\,0.1623]$ & $0.0044\;[-0.0073,\,0.0160]$ \\
16 & $0.0998\;[0.0928,\,0.1068]$ & $0.0178\;[0.0094,\,0.0262]$ & $0.1249\;[0.1142,\,0.1356]$ & $0.0046\;[-0.0053,\,0.0145]$ \\
17 & $0.0992\;[0.0859,\,0.1126]$ & $-0.0073\;[-0.0211,\,0.0065]$ & $0.1419\;[0.1265,\,0.1573]$ & $0.0002\;[-0.0145,\,0.0148]$ \\
18 & $0.1295\;[0.1217,\,0.1372]$ & $-0.0126\;[-0.0216,\,-0.0037]$ & $0.1486\;[0.1349,\,0.1623]$ & $0.0031\;[-0.0085,\,0.0148]$ \\
\bottomrule
\end{tabular}
\endgroup
\par\vspace{0.4em}
\begin{minipage}{\linewidth}
\footnotesize\raggedright
\textit{Note.} Values are mean inversion costs as fractions of the face--object gap, computed using 500 held-out source images (251 faces and 249 objects). Face cost is $C_F=\overline{a_{F,U}-a_{F,I}}$ and object cost is  $C_O=\overline{a_{O,I}-a_{O,U}}$, where $U$ and $I$ denote upright and inverted presentation. Positive costs indicate movement towards the wrong end of the face--object axis. Brackets give unadjusted 95\% one-sample $t$ confidence intervals on paired source-image differences. The representational FIE at each stage is $C_F-C_O$; for both image types it was significant at every stage after Bonferroni correction across the 19 stages (two-sided Welch tests; largest adjusted $p=.005$). Stage 0 is the input to the language model.
\end{minipage}
\end{table*}

\begin{table*}[htbp]
\centering
\caption{Representational face inversion effects for greyscale and Mooney stimuli at each stage.}
\label{tab:representational_fie_by_layer}
\begingroup
\footnotesize
\setlength{\tabcolsep}{3pt}
\begin{tabular}{@{}lcccccccc@{}}
\toprule
& \multicolumn{4}{c}{Greyscale} & \multicolumn{4}{c}{Mooney} \\
\cmidrule(lr){2-5}\cmidrule(l){6-9}
Stage & $\Delta$ [95\% CI] & $t$ & $p_{\mathrm{Bonf}}$ & $d$ & $\Delta$ [95\% CI] & $t$ & $p_{\mathrm{Bonf}}$ & $d$ \\
\midrule
0 (input) & $0.1751\;[0.1643,\,0.1858]$ & $31.91$ & $<.001$ & $2.85$ & $0.1282\;[0.1152,\,0.1412]$ & $19.37$ & $<.001$ & $1.73$ \\
1 & $0.0916\;[0.0806,\,0.1026]$ & $16.31$ & $<.001$ & $1.46$ & $0.0703\;[0.0577,\,0.0829]$ & $10.96$ & $<.001$ & $0.98$ \\
2 & $0.0944\;[0.0835,\,0.1053]$ & $17.06$ & $<.001$ & $1.53$ & $0.0759\;[0.0631,\,0.0887]$ & $11.65$ & $<.001$ & $1.04$ \\
3 & $0.0517\;[0.0398,\,0.0637]$ & $8.50$ & $<.001$ & $0.76$ & $0.0460\;[0.0331,\,0.0588]$ & $7.03$ & $<.001$ & $0.63$ \\
4 & $0.0188\;[0.0087,\,0.0289]$ & $3.66$ & $.005$ & $0.33$ & $0.0483\;[0.0359,\,0.0608]$ & $7.63$ & $<.001$ & $0.68$ \\
5 & $0.0749\;[0.0652,\,0.0845]$ & $15.29$ & $<.001$ & $1.37$ & $0.0566\;[0.0450,\,0.0682]$ & $9.57$ & $<.001$ & $0.86$ \\
6 & $0.0472\;[0.0378,\,0.0565]$ & $9.92$ & $<.001$ & $0.89$ & $0.0793\;[0.0662,\,0.0924]$ & $11.91$ & $<.001$ & $1.07$ \\
7 & $0.0701\;[0.0611,\,0.0792]$ & $15.20$ & $<.001$ & $1.36$ & $0.0940\;[0.0810,\,0.1070]$ & $14.19$ & $<.001$ & $1.27$ \\
8 & $0.0787\;[0.0686,\,0.0887]$ & $15.32$ & $<.001$ & $1.37$ & $0.1036\;[0.0899,\,0.1172]$ & $14.87$ & $<.001$ & $1.33$ \\
9 & $0.0997\;[0.0897,\,0.1097]$ & $19.53$ & $<.001$ & $1.75$ & $0.1121\;[0.0987,\,0.1256]$ & $16.39$ & $<.001$ & $1.47$ \\
10 & $0.1271\;[0.1181,\,0.1360]$ & $27.94$ & $<.001$ & $2.50$ & $0.1132\;[0.1008,\,0.1257]$ & $17.83$ & $<.001$ & $1.59$ \\
11 & $0.1353\;[0.1265,\,0.1441]$ & $30.24$ & $<.001$ & $2.70$ & $0.0989\;[0.0874,\,0.1104]$ & $16.94$ & $<.001$ & $1.52$ \\
12 & $0.1361\;[0.1269,\,0.1453]$ & $29.13$ & $<.001$ & $2.60$ & $0.1047\;[0.0929,\,0.1165]$ & $17.47$ & $<.001$ & $1.56$ \\
13 & $0.1647\;[0.1557,\,0.1737]$ & $36.01$ & $<.001$ & $3.22$ & $0.1698\;[0.1559,\,0.1837]$ & $23.98$ & $<.001$ & $2.14$ \\
14 & $0.1730\;[0.1600,\,0.1861]$ & $26.13$ & $<.001$ & $2.34$ & $0.1856\;[0.1693,\,0.2019]$ & $22.38$ & $<.001$ & $2.00$ \\
15 & $0.1085\;[0.0951,\,0.1220]$ & $15.87$ & $<.001$ & $1.42$ & $0.1458\;[0.1290,\,0.1626]$ & $17.09$ & $<.001$ & $1.53$ \\
16 & $0.0820\;[0.0711,\,0.0930]$ & $14.75$ & $<.001$ & $1.32$ & $0.1203\;[0.1058,\,0.1349]$ & $16.25$ & $<.001$ & $1.45$ \\
17 & $0.1065\;[0.0874,\,0.1257]$ & $10.93$ & $<.001$ & $0.98$ & $0.1418\;[0.1206,\,0.1629]$ & $13.16$ & $<.001$ & $1.18$ \\
18 & $0.1421\;[0.1303,\,0.1539]$ & $23.60$ & $<.001$ & $2.11$ & $0.1454\;[0.1275,\,0.1634]$ & $15.94$ & $<.001$ & $1.42$ \\
\bottomrule
\end{tabular}
\endgroup
\par\vspace{0.4em}
\begin{minipage}{\linewidth}
\footnotesize\raggedright
\textit{Note.} Values use 500 held-out source images (251 faces and 249 objects). $\Delta$ is the representational FIE, $C_F-C_O$: the mean inversion cost for faces minus that for objects, as fractions of the face--object gap. Brackets give unadjusted 95\% Welch confidence intervals. Two-sided Welch $t$-tests compare per-image inversion costs between categories (df $=447.9$--$497.9$); Cohen's $d$ uses the pooled SD of these costs. $p_{\mathrm{Bonf}}$ is the $p$-value after Bonferroni correction across the 19 stages. Bold marks the largest $\Delta$ and the largest $d$ for each image type. Stage 0 is the input to the language model.
\end{minipage}
\end{table*}

\begin{table*}[htbp]
\centering
\caption{Mooney amplification of the face inversion cost and of the representational FIE at each stage.}
\label{tab:mooney_amplification}
\begingroup
\footnotesize
\setlength{\tabcolsep}{3pt}
\begin{tabular}{@{}lrrrrrrrr@{}}
\toprule
& \multicolumn{4}{c}{Face cost} & \multicolumn{4}{c}{FIE} \\
\cmidrule(lr){2-5}\cmidrule(l){6-9}
Stage & $\Delta$ [95\% CI] & $t$ & $p_{\mathrm{Bonf}}$ & $d$ & $\Delta$ [95\% CI] & $t$ & $p_{\mathrm{Bonf}}$ & $d$ \\
\midrule
0 (input) & $-0.0272\;[-0.0393,\,-0.0151]$ & $-4.43$ & $<.001$ & $-0.28$ & $-0.0469\;[-0.0633,\,-0.0304]$ & $-5.60$ & $<.001$ & $-0.50$ \\
1 & $-0.0316\;[-0.0439,\,-0.0194]$ & $-5.09$ & $<.001$ & $-0.32$ & $-0.0213\;[-0.0378,\,-0.0048]$ & $-2.53$ & $.220$ & $-0.23$ \\
2 & $-0.0178\;[-0.0298,\,-0.0057]$ & $-2.89$ & $.079$ & $-0.18$ & $-0.0185\;[-0.0352,\,-0.0018]$ & $-2.18$ & $.562$ & $-0.20$ \\
3 & $-0.0078\;[-0.0200,\,0.0043]$ & $-1.27$ & $1.000$ & $-0.08$ & $-0.0057\;[-0.0230,\,0.0115]$ & $-0.65$ & $1.000$ & $-0.06$ \\
4 & $0.0225\;[0.0116,\,0.0334]$ & $4.05$ & $.001$ & $0.26$ & $0.0295\;[0.0140,\,0.0451]$ & $3.73$ & $.004$ & $0.33$ \\
5 & $-0.0194\;[-0.0297,\,-0.0091]$ & $-3.72$ & $.005$ & $-0.23$ & $-0.0183\;[-0.0329,\,-0.0036]$ & $-2.45$ & $.279$ & $-0.22$ \\
6 & $0.0320\;[0.0211,\,0.0430]$ & $5.75$ & $<.001$ & $0.36$ & $0.0322\;[0.0166,\,0.0477]$ & $4.06$ & $.001$ & $0.36$ \\
7 & $0.0233\;[0.0122,\,0.0344]$ & $4.14$ & $<.001$ & $0.26$ & $0.0238\;[0.0084,\,0.0392]$ & $3.04$ & $.047$ & $0.27$ \\
8 & $0.0274\;[0.0155,\,0.0393]$ & $4.54$ & $<.001$ & $0.29$ & $0.0249\;[0.0083,\,0.0415]$ & $2.94$ & $.065$ & $0.26$ \\
9 & $0.0128\;[0.0011,\,0.0246]$ & $2.15$ & $.619$ & $0.14$ & $0.0124\;[-0.0039,\,0.0288]$ & $1.50$ & $1.000$ & $0.13$ \\
10 & $-0.0083\;[-0.0194,\,0.0028]$ & $-1.47$ & $1.000$ & $-0.09$ & $-0.0138\;[-0.0288,\,0.0012]$ & $-1.81$ & $1.000$ & $-0.16$ \\
11 & $-0.0310\;[-0.0411,\,-0.0208]$ & $-6.02$ & $<.001$ & $-0.38$ & $-0.0364\;[-0.0505,\,-0.0224]$ & $-5.08$ & $<.001$ & $-0.45$ \\
12 & $-0.0168\;[-0.0275,\,-0.0062]$ & $-3.11$ & $.040$ & $-0.20$ & $-0.0314\;[-0.0460,\,-0.0169]$ & $-4.24$ & $<.001$ & $-0.38$ \\
13 & $0.0335\;[0.0208,\,0.0462]$ & $5.18$ & $<.001$ & $0.33$ & $0.0051\;[-0.0112,\,0.0215]$ & $0.62$ & $1.000$ & $0.06$ \\
14 & $0.0463\;[0.0314,\,0.0612]$ & $6.12$ & $<.001$ & $0.39$ & $0.0126\;[-0.0081,\,0.0333]$ & $1.19$ & $1.000$ & $0.11$ \\
15 & $0.0488\;[0.0338,\,0.0638]$ & $6.41$ & $<.001$ & $0.40$ & $0.0373\;[0.0157,\,0.0589]$ & $3.39$ & $.014$ & $0.30$ \\
16 & $0.0251\;[0.0124,\,0.0377]$ & $3.90$ & $.002$ & $0.25$ & $0.0383\;[0.0204,\,0.0562]$ & $4.20$ & $<.001$ & $0.38$ \\
17 & $0.0427\;[0.0218,\,0.0635]$ & $4.03$ & $.001$ & $0.25$ & $0.0352\;[0.0062,\,0.0643]$ & $2.39$ & $.331$ & $0.21$ \\
18 & $0.0191\;[0.0038,\,0.0344]$ & $2.46$ & $.278$ & $0.16$ & $0.0033\;[-0.0178,\,0.0245]$ & $0.31$ & $1.000$ & $0.03$ \\
\bottomrule
\end{tabular}
\endgroup
\par\vspace{0.4em}
\begin{minipage}{\linewidth}
\footnotesize\raggedright
\textit{Note.} Values use 500 held-out source images (251 faces and 249 objects) and are fractions of the face--object gap. Positive values indicate a larger effect of inversion for Mooney than for greyscale stimuli. Face cost: the inversion cost of each face in its Mooney version minus that in its greyscale version, tested with a two-sided one-sample $t$-test (250 df); $d$ is the mean difference divided by its SD. FIE: the Mooney FIE minus the greyscale FIE (category $\times$ inversion $\times$ image-type interaction), tested with a two-sided Welch $t$-test on per-image differences (df $=477.4$--$497.9$); $d$ uses the pooled SD of these differences. Brackets give unadjusted 95\% confidence intervals. $p_{\mathrm{Bonf}}$ is the $p$-value after Bonferroni correction across the 19 stages. Stage 0 is the input to the language model.
\end{minipage}
\end{table*}

\begin{table*}[htbp]
\centering
\caption{Representational inversion costs in the category detection task at each stage.}
\label{tab:detection_representation}
\begingroup\small\setlength{\tabcolsep}{3pt}
\begin{tabular}{@{}lrrrrrrrrrr@{}}
\toprule
& \multicolumn{5}{c}{Mooney} & \multicolumn{5}{c}{Greyscale} \\
\cmidrule(lr){2-6}\cmidrule(l){7-11}
Stage & Face & Car & House & TV & FIE [95\% CI] & Face & Car & House & TV & FIE [95\% CI] \\
\midrule
Encoder & $0.098$ & $0.125$ & $0.040$ & $0.051$ & $0.026\;[-0.002,\,0.050]$ & $0.054$ & $0.223$ & $0.190$ & $0.046$ & $-0.099^{*}\;[-0.125,\,-0.073]$ \\
\addlinespace
0 (input) & $0.088$ & $0.131$ & $0.037$ & $0.064$ & $0.011\;[-0.017,\,0.035]$ & $0.103$ & $0.204$ & $0.193$ & $0.029$ & $-0.039\;[-0.066,\,-0.013]$ \\
1 & $0.025$ & $0.133$ & $0.026$ & $0.065$ & $-0.050^{*}\;[-0.080,\,-0.022]$ & $0.036$ & $0.286$ & $0.148$ & $0.113$ & $-0.146^{*}\;[-0.171,\,-0.120]$ \\
2 & $0.020$ & $0.134$ & $0.032$ & $0.068$ & $-0.058^{*}\;[-0.089,\,-0.029]$ & $0.019$ & $0.303$ & $0.148$ & $0.103$ & $-0.166^{*}\;[-0.192,\,-0.140]$ \\
3 & $-0.002$ & $0.136$ & $0.047$ & $0.068$ & $-0.086^{*}\;[-0.119,\,-0.055]$ & $-0.012$ & $0.353$ & $0.168$ & $0.086$ & $-0.214^{*}\;[-0.243,\,-0.184]$ \\
4 & $0.001$ & $0.137$ & $0.047$ & $0.071$ & $-0.084^{*}\;[-0.115,\,-0.055]$ & $-0.034$ & $0.310$ & $0.172$ & $0.091$ & $-0.226^{*}\;[-0.252,\,-0.198]$ \\
5 & $0.003$ & $0.127$ & $0.040$ & $0.074$ & $-0.077^{*}\;[-0.106,\,-0.050]$ & $0.013$ & $0.386$ & $0.167$ & $0.104$ & $-0.206^{*}\;[-0.233,\,-0.181]$ \\
6 & $0.038$ & $0.125$ & $0.038$ & $0.058$ & $-0.036\;[-0.064,\,-0.008]$ & $-0.015$ & $0.446$ & $0.129$ & $0.105$ & $-0.242^{*}\;[-0.266,\,-0.218]$ \\
7 & $0.063$ & $0.124$ & $0.033$ & $0.053$ & $-0.007\;[-0.035,\,0.019]$ & $-0.002$ & $0.375$ & $0.110$ & $0.113$ & $-0.201^{*}\;[-0.224,\,-0.179]$ \\
8 & $0.081$ & $0.127$ & $0.027$ & $0.052$ & $0.013\;[-0.015,\,0.038]$ & $0.024$ & $0.357$ & $0.063$ & $0.103$ & $-0.150^{*}\;[-0.172,\,-0.128]$ \\
9 & $0.093$ & $0.131$ & $0.031$ & $0.052$ & $0.021\;[-0.007,\,0.048]$ & $0.036$ & $0.268$ & $0.108$ & $0.116$ & $-0.128^{*}\;[-0.149,\,-0.107]$ \\
10 & $0.068$ & $0.124$ & $0.029$ & $0.049$ & $0.001\;[-0.024,\,0.025]$ & $0.025$ & $0.244$ & $0.087$ & $0.102$ & $-0.119^{*}\;[-0.139,\,-0.099]$ \\
11 & $0.079$ & $0.130$ & $0.030$ & $0.050$ & $0.009\;[-0.015,\,0.031]$ & $0.059$ & $0.196$ & $0.086$ & $0.106$ & $-0.070^{*}\;[-0.090,\,-0.051]$ \\
12 & $0.098$ & $0.131$ & $0.033$ & $0.051$ & $0.026\;[0.000,\,0.051]$ & $0.064$ & $0.236$ & $0.065$ & $0.101$ & $-0.070^{*}\;[-0.089,\,-0.051]$ \\
13 & $0.135$ & $0.137$ & $0.032$ & $0.041$ & $0.065^{*}\;[0.036,\,0.092]$ & $0.064$ & $0.199$ & $0.042$ & $0.078$ & $-0.042^{*}\;[-0.060,\,-0.024]$ \\
14 & $0.182$ & $0.128$ & $0.045$ & $0.034$ & $0.114^{*}\;[0.075,\,0.149]$ & $0.144$ & $0.195$ & $0.074$ & $0.049$ & $0.038\;[0.010,\,0.068]$ \\
15 & $0.163$ & $0.121$ & $0.048$ & $0.027$ & $0.098^{*}\;[0.059,\,0.133]$ & $0.094$ & $0.182$ & $0.117$ & $0.055$ & $-0.024\;[-0.053,\,0.006]$ \\
16 & $0.121$ & $0.108$ & $0.042$ & $0.029$ & $0.061^{*}\;[0.027,\,0.093]$ & $0.080$ & $0.223$ & $0.133$ & $0.070$ & $-0.062^{*}\;[-0.087,\,-0.035]$ \\
17 & $0.139$ & $0.133$ & $0.035$ & $0.012$ & $0.079^{*}\;[0.034,\,0.122]$ & $0.125$ & $0.256$ & $0.144$ & $0.091$ & $-0.039\;[-0.079,\,0.002]$ \\
18 & $0.141$ & $0.127$ & $0.025$ & $0.028$ & $0.081^{*}\;[0.044,\,0.115]$ & $0.063$ & $0.201$ & $0.077$ & $0.053$ & $-0.047^{*}\;[-0.070,\,-0.023]$ \\
\bottomrule
\end{tabular}
\endgroup
\par\vspace{0.4em}
\begin{minipage}{\linewidth}
\footnotesize\raggedright
\textit{Note.} Values are mean upright-minus-inverted axis positions for each category's own held-out images (50 per category) under its own prompt (``Is there a \textit{X} in this image?''). Each prompt has its own axis, fitted at each stage on upright greyscale calibration images, from the mean of the other four categories (0) to the mean of the target category (1). Positive values indicate movement away from the target end of the axis. The FIE is the face cost minus the mean cost for car, house and TV; chair, which failed the behavioural manipulation check, is excluded. Brackets give 95\% bootstrap confidence intervals (2,000 resamples of source images within category); $^{*}$the FIE differed from zero after Bonferroni correction across the 20 stages (bootstrap $p<.05/20$). Encoder: output of the final vision-encoder layer (SigLIP layer 27), before the projector. Layer 13 and the encoder output were the planned tests; the other stages are exploratory.
\end{minipage}
\end{table*}

\begin{table*}[htbp]
\centering
\caption{Representational face inversion effects for scrambled greyscale and Mooney stimuli at each stage.}
\label{tab:scrambled_fie_by_layer}
\begingroup
\footnotesize
\setlength{\tabcolsep}{3pt}
\begin{tabular}{@{}lrrrrrrrr@{}}
\toprule
& \multicolumn{4}{c}{Greyscale} & \multicolumn{4}{c}{Mooney} \\
\cmidrule(lr){2-5}\cmidrule(l){6-9}
Stage & $\Delta$ [95\% CI] & $t$ & $p_{\mathrm{Bonf}}$ & $d$ & $\Delta$ [95\% CI] & $t$ & $p_{\mathrm{Bonf}}$ & $d$ \\
\midrule
0 (input) & $0.0573\;[0.0488,\,0.0657]$ & $13.33$ & $<.001$ & $1.19$ & $0.0072\;[-0.0023,\,0.0167]$ & $1.49$ & $1.000$ & $0.13$ \\
1 & $0.0182\;[0.0094,\,0.0270]$ & $4.06$ & $.001$ & $0.36$ & $0.0041\;[-0.0049,\,0.0131]$ & $0.90$ & $1.000$ & $0.08$ \\
2 & $0.0329\;[0.0241,\,0.0417]$ & $7.35$ & $<.001$ & $0.66$ & $0.0033\;[-0.0058,\,0.0124]$ & $0.72$ & $1.000$ & $0.06$ \\
3 & $0.0231\;[0.0134,\,0.0328]$ & $4.68$ & $<.001$ & $0.42$ & $0.0032\;[-0.0063,\,0.0126]$ & $0.66$ & $1.000$ & $0.06$ \\
4 & $0.0327\;[0.0238,\,0.0416]$ & $7.20$ & $<.001$ & $0.64$ & $0.0061\;[-0.0027,\,0.0148]$ & $1.36$ & $1.000$ & $0.12$ \\
5 & $0.0330\;[0.0245,\,0.0415]$ & $7.64$ & $<.001$ & $0.68$ & $0.0070\;[-0.0013,\,0.0153]$ & $1.67$ & $1.000$ & $0.15$ \\
6 & $0.0455\;[0.0366,\,0.0544]$ & $10.00$ & $<.001$ & $0.89$ & $0.0088\;[-0.0001,\,0.0176]$ & $1.95$ & $.993$ & $0.17$ \\
7 & $0.0468\;[0.0386,\,0.0551]$ & $11.14$ & $<.001$ & $1.00$ & $0.0092\;[0.0002,\,0.0181]$ & $2.02$ & $.840$ & $0.18$ \\
8 & $0.0522\;[0.0430,\,0.0613]$ & $11.19$ & $<.001$ & $1.00$ & $0.0075\;[-0.0016,\,0.0166]$ & $1.62$ & $1.000$ & $0.15$ \\
9 & $0.0477\;[0.0394,\,0.0560]$ & $11.31$ & $<.001$ & $1.01$ & $0.0080\;[-0.0009,\,0.0168]$ & $1.77$ & $1.000$ & $0.16$ \\
10 & $0.0691\;[0.0613,\,0.0770]$ & $17.29$ & $<.001$ & $1.55$ & $0.0084\;[0.0000,\,0.0167]$ & $1.97$ & $.941$ & $0.18$ \\
11 & $0.0704\;[0.0622,\,0.0785]$ & $16.93$ & $<.001$ & $1.51$ & $0.0065\;[-0.0008,\,0.0138]$ & $1.75$ & $1.000$ & $0.16$ \\
12 & $0.0642\;[0.0559,\,0.0724]$ & $15.30$ & $<.001$ & $1.37$ & $0.0088\;[0.0016,\,0.0160]$ & $2.40$ & $.316$ & $0.21$ \\
13 & $0.0648\;[0.0567,\,0.0729]$ & $15.79$ & $<.001$ & $1.41$ & $0.0124\;[0.0036,\,0.0212]$ & $2.76$ & $.115$ & $0.25$ \\
14 & $0.0605\;[0.0489,\,0.0721]$ & $10.25$ & $<.001$ & $0.92$ & $0.0148\;[0.0018,\,0.0277]$ & $2.24$ & $.491$ & $0.20$ \\
15 & $-0.0087\;[-0.0213,\,0.0040]$ & $-1.35$ & $1.000$ & $-0.12$ & $0.0178\;[0.0035,\,0.0320]$ & $2.45$ & $.275$ & $0.22$ \\
16 & $-0.0186\;[-0.0294,\,-0.0078]$ & $-3.39$ & $.015$ & $-0.30$ & $0.0135\;[0.0031,\,0.0238]$ & $2.56$ & $.207$ & $0.23$ \\
17 & $-0.0162\;[-0.0336,\,0.0011]$ & $-1.84$ & $1.000$ & $-0.16$ & $0.0218\;[0.0027,\,0.0409]$ & $2.24$ & $.480$ & $0.20$ \\
18 & $0.0159\;[0.0044,\,0.0273]$ & $2.73$ & $.127$ & $0.24$ & $0.0227\;[0.0096,\,0.0358]$ & $3.41$ & $.013$ & $0.31$ \\
\bottomrule
\end{tabular}
\endgroup
\par\vspace{0.4em}
\begin{minipage}{\linewidth}
\footnotesize\raggedright
\textit{Note.} Values use scrambled versions of the 500 held-out source images (251 faces and 249 objects), projected onto the face--object axis defined and rescaled using unscrambled calibration images. $\Delta$ is the representational FIE, $C_F-C_O$, as fractions of the face--object gap. Brackets give unadjusted 95\% Welch confidence intervals. Two-sided Welch $t$-tests compare per-image inversion costs between categories (df $=408.0$--$498.0$); Cohen's $d$ uses the pooled SD of these costs. $p_{\mathrm{Bonf}}$ is the $p$-value after Bonferroni correction across the 19 stages. Stage 0 is the input to the language model.
\end{minipage}
\end{table*}

\begin{figure*}[ht]
  \centering
  \includegraphics[width=0.9\linewidth]{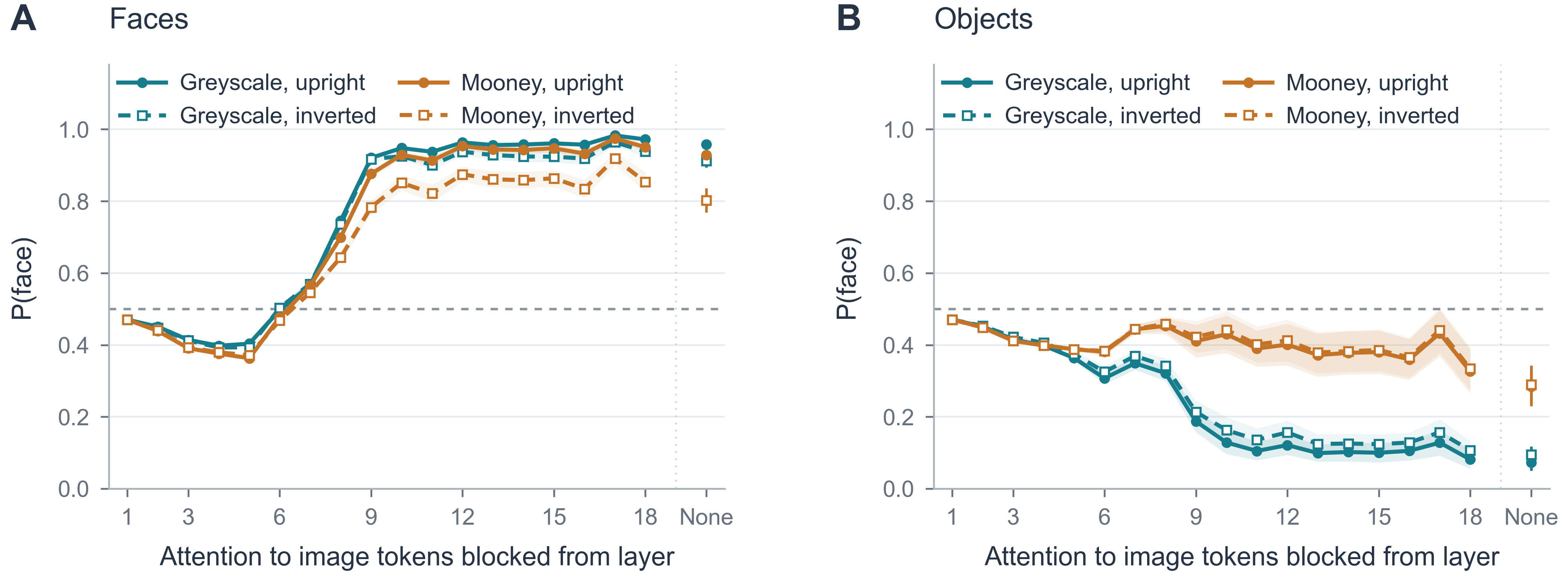}
  \caption{\textbf{The model's response depends on the image tokens mainly in early and middle layers.} $P(\mathrm{face})$ for faces (A) and objects (B) when text tokens were prevented from attending to image tokens in the named layer and all later layers, for upright (solid) and inverted (dashed) greyscale and Mooney versions of 50 face and 50 object images. None denotes the unmodified model. Blocking from layer 1 removes all access to the image. The dashed horizontal line marks $P(\mathrm{face})=0.5$. Shading and error bars show unadjusted 95\% confidence intervals.}
  \label{fig:attention_knockout}
\end{figure*}

\begin{table*}[htbp]
\centering
\caption{Change in $P(\mathrm{face})$ after steering image-token activations at each stage.}
\label{tab:steering_layer_sweep}
\begingroup
\footnotesize
\setlength{\tabcolsep}{3pt}
\begin{tabular}{@{}lrrrrr@{}}
\toprule
& & \multicolumn{2}{c}{Faces, steered towards objects ($-1\times$)} & \multicolumn{2}{c}{Objects, steered towards faces ($+1\times$)} \\
\cmidrule(lr){3-4}\cmidrule(l){5-6}
Stage & $|\alpha|$ & Face direction & Random direction & Face direction & Random direction \\
\midrule
0 & $7.0$ & $-0.106\;[-0.115,\,-0.097]$$^{*}$ & $-0.001\;[-0.006,\,0.003]$ & $0.088\;[0.075,\,0.101]$$^{*}$ & $0.000\;[-0.003,\,0.003]$ \\
1 & $17.2$ & $-0.129\;[-0.139,\,-0.119]$$^{*}$ & $-0.001\;[-0.003,\,0.002]$ & $0.123\;[0.108,\,0.137]$$^{*}$ & $0.000\;[-0.002,\,0.002]$ \\
2 & $15.0$ & $-0.129\;[-0.138,\,-0.120]$$^{*}$ & $-0.004\;[-0.007,\,-0.001]$ & $0.113\;[0.100,\,0.126]$$^{*}$ & $-0.002\;[-0.004,\,0.000]$ \\
3 & $13.9$ & $-0.144\;[-0.154,\,-0.134]$$^{*}$ & $-0.003\;[-0.006,\,0.000]$ & $0.135\;[0.121,\,0.149]$$^{*}$ & $-0.002\;[-0.005,\,0.001]$ \\
4 & $15.0$ & $-0.105\;[-0.114,\,-0.097]$$^{*}$ & $-0.004\;[-0.008,\,0.000]$ & $0.057\;[0.049,\,0.066]$$^{*}$ & $-0.003\;[-0.007,\,0.001]$ \\
5 & $14.2$ & $-0.103\;[-0.111,\,-0.095]$$^{*}$ & $-0.002\;[-0.007,\,0.002]$ & $0.080\;[0.069,\,0.091]$$^{*}$ & $0.001\;[-0.002,\,0.005]$ \\
6 & $16.3$ & $-0.200\;[-0.212,\,-0.189]$$^{*}$ & $-0.007\;[-0.012,\,-0.001]$ & $0.086\;[0.076,\,0.097]$$^{*}$ & $-0.002\;[-0.007,\,0.003]$ \\
7 & $17.2$ & $-0.248\;[-0.258,\,-0.238]$$^{*}$ & $-0.017\;[-0.024,\,-0.009]$ & $0.096\;[0.083,\,0.110]$$^{*}$ & $-0.004\;[-0.010,\,0.002]$ \\
8 & $17.7$ & $-0.217\;[-0.228,\,-0.206]$$^{*}$ & $-0.006\;[-0.012,\,-0.001]$ & $0.078\;[0.066,\,0.090]$$^{*}$ & $-0.002\;[-0.006,\,0.003]$ \\
9 & $18.0$ & $-0.070\;[-0.075,\,-0.064]$$^{*}$ & $-0.014\;[-0.018,\,-0.010]$ & $0.004\;[-0.002,\,0.010]$\phantom{$^{*}$} & $-0.002\;[-0.007,\,0.003]$ \\
10 & $18.0$ & $-0.060\;[-0.064,\,-0.055]$$^{*}$ & $-0.006\;[-0.010,\,-0.002]$ & $-0.006\;[-0.011,\,-0.001]$\phantom{$^{*}$} & $-0.001\;[-0.005,\,0.003]$ \\
11 & $19.4$ & $-0.011\;[-0.013,\,-0.008]$$^{*}$ & $0.001\;[-0.003,\,0.004]$ & $-0.020\;[-0.022,\,-0.017]$$^{*}$ & $0.004\;[0.001,\,0.007]$ \\
12 & $21.6$ & $-0.005\;[-0.007,\,-0.003]$$^{*}$ & $0.000\;[-0.003,\,0.003]$ & $-0.023\;[-0.025,\,-0.021]$$^{*}$ & $0.004\;[0.001,\,0.007]$ \\
13 & $23.8$ & $-0.002\;[-0.003,\,0.000]$\phantom{$^{*}$} & $-0.001\;[-0.002,\,0.001]$ & $-0.012\;[-0.014,\,-0.011]$$^{*}$ & $0.001\;[-0.001,\,0.003]$ \\
14 & $27.0$ & $0.000\;[-0.001,\,0.002]$\phantom{$^{*}$} & $0.000\;[-0.002,\,0.002]$ & $-0.009\;[-0.010,\,-0.007]$$^{*}$ & $0.001\;[-0.001,\,0.003]$ \\
15 & $38.3$ & $-0.002\;[-0.003,\,0.000]$$^{*}$ & $0.003\;[0.001,\,0.004]$ & $0.013\;[0.011,\,0.015]$$^{*}$ & $0.006\;[0.004,\,0.009]$ \\
16 & $42.3$ & $-0.006\;[-0.006,\,-0.005]$$^{*}$ & $0.001\;[0.000,\,0.003]$ & $0.020\;[0.018,\,0.022]$$^{*}$ & $0.004\;[0.002,\,0.006]$ \\
17 & $45.1$ & $0.006\;[0.005,\,0.007]$$^{*}$ & $0.000\;[-0.001,\,0.001]$ & $-0.008\;[-0.009,\,-0.007]$$^{*}$ & $0.000\;[-0.001,\,0.000]$ \\
18 & $7.1$ & $0.000\;[0.000,\,0.000]$\phantom{$^{*}$} & $0.000\;[0.000,\,0.000]$ & $0.000\;[0.000,\,0.000]$\phantom{$^{*}$} & $0.000\;[0.000,\,0.000]$ \\
\bottomrule
\end{tabular}
\endgroup
\par\vspace{0.4em}
\begin{minipage}{\linewidth}
\footnotesize\raggedright
\textit{Note.} Values are mean change in $P(\mathrm{face})$ [95\% CI] relative to the unsteered response, for 50 face and 50 object source images from the held-out analysis set, each averaged over its upright and inverted greyscale and Mooney versions. At each stage, a vector of length $|\alpha|$ was added to all image-token activations, where $|\alpha|$ is the difference between the mean projections of upright greyscale calibration faces and objects at that stage. Face direction: the vector lay along the face direction, pointing towards the object end for faces and the face end for objects. Random direction: the vector lay along a random direction orthogonal to the face direction, drawn separately for each stimulus and stage. Brackets give unadjusted 95\% one-sample $t$ confidence intervals. $^{*}$The face direction differed from the random direction within source image (two-sided paired $t$-test, $p < .05$ after Bonferroni correction across the 19 stages). Stage 0 is the input to the language model. Steering the final stage cannot affect the response, because no attention layer follows it.
\end{minipage}
\end{table*}

\begin{table*}[htbp]
\centering
\caption{Mean $P(\mathrm{face})$ as a function of steering magnitude at layer 7.}
\label{tab:steering_dose_response}
\begingroup
\footnotesize
\setlength{\tabcolsep}{3pt}
\begin{tabular}{@{}lrrrrrrrrr@{}}
\toprule
Stimuli & $-2.0\times$ & $-1.5\times$ & $-1.0\times$ & $-0.5\times$ & None & $+0.5\times$ & $+1.0\times$ & $+1.5\times$ & $+2.0\times$ \\
\midrule
\multicolumn{10}{@{}l}{\textit{Faces}} \\
Greyscale, upright & $0.334$ & $0.579$ & $0.864$ & $0.943$ & $0.956$ & $0.957$ & $0.959$ & $0.967$ & $0.963$ \\
Greyscale, inverted & $0.228$ & $0.342$ & $0.628$ & $0.863$ & $0.929$ & $0.946$ & $0.958$ & $0.971$ & $0.973$ \\
Mooney, upright & $0.283$ & $0.447$ & $0.699$ & $0.867$ & $0.927$ & $0.947$ & $0.960$ & $0.975$ & $0.978$ \\
Mooney, inverted & $0.221$ & $0.315$ & $0.467$ & $0.650$ & $0.791$ & $0.874$ & $0.924$ & $0.954$ & $0.965$ \\
Random direction & -- & -- & -- & -- & -- & $0.898$ & $0.886$ & $0.859$ & $0.815$ \\
\addlinespace
\multicolumn{10}{@{}l}{\textit{Objects}} \\
Greyscale, upright & $0.082$ & $0.065$ & $0.056$ & $0.055$ & $0.060$ & $0.070$ & $0.083$ & $0.116$ & $0.181$ \\
Greyscale, inverted & $0.089$ & $0.075$ & $0.068$ & $0.069$ & $0.076$ & $0.086$ & $0.101$ & $0.138$ & $0.211$ \\
Mooney, upright & $0.124$ & $0.147$ & $0.187$ & $0.248$ & $0.329$ & $0.410$ & $0.484$ & $0.571$ & $0.668$ \\
Mooney, inverted & $0.114$ & $0.134$ & $0.174$ & $0.234$ & $0.306$ & $0.379$ & $0.450$ & $0.542$ & $0.646$ \\
Random direction & -- & -- & -- & -- & -- & $0.191$ & $0.188$ & $0.192$ & $0.216$ \\
\bottomrule
\end{tabular}
\endgroup
\par\vspace{0.4em}
\begin{minipage}{\linewidth}
\footnotesize\raggedright
\textit{Note.} Values use 50 face and 50 object source images from the held-out analysis set, none of which were used in the layer sweep. Steering magnitude is a multiple of the difference between the mean projections of upright greyscale calibration faces and objects at layer 7 ($|\alpha|=17.2$ at $1\times$). Negative multiples steer image-token activations towards the object end of the face--object axis and positive multiples towards the face end. Random direction gives the mean across all four conditions when a vector of the same length was added along a random direction orthogonal to the face direction; its sign is arbitrary, so only positive multiples were run.
\end{minipage}
\end{table*}

\begin{table*}[htbp]
\centering
\caption{Steering faces towards objects at layer 7: steering required, starting position and sensitivity.}
\label{tab:steering_shift}
\begingroup
\footnotesize
\setlength{\tabcolsep}{4pt}
\begin{tabular}{@{}lrrrr@{}}
\toprule
& Starting position & Steering required & Unsteered response & Sensitivity: change in  \\
& on face--object axis & to change response & log-odds $P(\mathrm{face})$  & log-odds, $0$ to $-0.5\times$ \\
\midrule
Greyscale, upright & $0.999\;[0.958,\,1.040]$ & $1.60\;[1.54,\,1.67]$ & $3.44\;[3.18,\,3.70]$ & $0.24\;[0.19,\,0.30]$ \\
Greyscale, inverted & $0.925\;[0.887,\,0.963]$ & $1.19\;[1.14,\,1.25]$ & $2.80\;[2.59,\,3.01]$ & $0.78\;[0.74,\,0.83]$ \\
Mooney, upright & $0.832\;[0.813,\,0.851]$ & $1.35\;[1.26,\,1.45]$ & $2.90\;[2.65,\,3.15]$ & $0.77\;[0.71,\,0.83]$ \\
Mooney, inverted & $0.736\;[0.710,\,0.763]$ & $0.84\;[0.71,\,0.98]$ & $1.61\;[1.30,\,1.92]$ & $0.89\;[0.81,\,0.96]$ \\
\addlinespace
\multicolumn{5}{@{}l}{\textit{Differences between conditions}} \\
Greyscale, upright $-$ inverted & $0.068\;[0.056,\,0.081]$ & $0.41\;[0.34,\,0.48]$ & $0.64\;[0.38,\,0.90]$ & $-0.54\;[-0.61,\,-0.47]$ \\
Mooney, upright $-$ inverted & $0.096\;[0.069,\,0.123]$ & $0.54\;[0.41,\,0.68]$ & $1.29\;[0.97,\,1.61]$ & $-0.11\;[-0.21,\,-0.02]$ \\
Mooney $-$ greyscale, upright & $-0.167\;[-0.210,\,-0.124]$ & $-0.27\;[-0.38,\,-0.16]$ & $-0.54\;[-0.84,\,-0.24]$ & $0.53\;[0.45,\,0.61]$ \\
Mooney $-$ greyscale, inverted & $-0.180\;[-0.225,\,-0.136]$ & $-0.35\;[-0.48,\,-0.21]$ & $-1.19\;[-1.54,\,-0.85]$ & $0.10\;[0.01,\,0.19]$ \\
U $-$ I, M $-$ G & $0.028\;[0.000,\,0.056]$ & $0.11\;[-0.04,\,0.26]$ & $0.65\;[0.26,\,1.04]$ & $0.43\;[0.31,\,0.55]$ \\
\bottomrule
\end{tabular}
\endgroup
\par\vspace{0.4em}
\begin{minipage}{\linewidth}
\footnotesize\raggedright
\textit{Note.} Means [unadjusted 95\% CI] across the 50 face images in
Table~\ref{tab:steering_dose_response}. Starting position is the axis position of the unsteered
image tokens at layer 7. Steering required to change response is the steering towards objects
at which $P(\mathrm{face})$ first fell to 0.5, interpolated linearly between tested magnitudes. Both
are in units of the face--object gap, so if the response depended only on axis position, differences
in the two would be equal. Sensitivity is the reduction in the log-odds of $P(\mathrm{face})$ from
no steering to $-0.5\times$. Differences are computed within image; U $-$ I, M $-$ G is the
Mooney minus greyscale difference in the upright minus inverted contrast, i.e.\ the amplification of
the inversion effect for Mooney faces. Four upright greyscale faces did
not reach 0.5 within the tested range; they are excluded from the steering required for that
condition and from the differences involving it in the first two columns.
\end{minipage}
\end{table*}

\begin{table*}[htbp]
\centering
\caption{Mean $P(\mathrm{face})$ when text tokens were prevented from attending to image tokens from a given layer onwards.}
\label{tab:attention_knockout}
\begingroup
\footnotesize
\setlength{\tabcolsep}{3pt}
\begin{tabular}{@{}lrrrrrrrr@{}}
\toprule
& \multicolumn{4}{c}{Faces} & \multicolumn{4}{c}{Objects} \\
\cmidrule(lr){2-5}\cmidrule(l){6-9}
& \multicolumn{2}{c}{Greyscale} & \multicolumn{2}{c}{Mooney} & \multicolumn{2}{c}{Greyscale} & \multicolumn{2}{c}{Mooney} \\
\cmidrule(lr){2-3}\cmidrule(lr){4-5}\cmidrule(lr){6-7}\cmidrule(l){8-9}
Blocked from & Upright & Inverted & Upright & Inverted & Upright & Inverted & Upright & Inverted \\
\midrule
Layer 1 & $0.470$ & $0.470$ & $0.470$ & $0.470$ & $0.470$ & $0.470$ & $0.470$ & $0.470$ \\
Layer 2 & $0.451$ & $0.447$ & $0.439$ & $0.440$ & $0.451$ & $0.453$ & $0.449$ & $0.449$ \\
Layer 3 & $0.414$ & $0.412$ & $0.391$ & $0.393$ & $0.415$ & $0.422$ & $0.411$ & $0.411$ \\
Layer 4 & $0.398$ & $0.393$ & $0.376$ & $0.379$ & $0.398$ & $0.406$ & $0.398$ & $0.399$ \\
Layer 5 & $0.403$ & $0.393$ & $0.363$ & $0.371$ & $0.364$ & $0.374$ & $0.388$ & $0.388$ \\
Layer 6 & $0.497$ & $0.503$ & $0.477$ & $0.468$ & $0.307$ & $0.325$ & $0.381$ & $0.383$ \\
Layer 7 & $0.566$ & $0.570$ & $0.565$ & $0.546$ & $0.349$ & $0.369$ & $0.444$ & $0.445$ \\
Layer 8 & $0.746$ & $0.736$ & $0.699$ & $0.643$ & $0.321$ & $0.341$ & $0.453$ & $0.458$ \\
Layer 9 & $0.921$ & $0.917$ & $0.876$ & $0.783$ & $0.187$ & $0.213$ & $0.411$ & $0.422$ \\
Layer 10 & $0.948$ & $0.925$ & $0.929$ & $0.851$ & $0.128$ & $0.163$ & $0.430$ & $0.442$ \\
Layer 11 & $0.937$ & $0.901$ & $0.913$ & $0.822$ & $0.105$ & $0.136$ & $0.390$ & $0.402$ \\
Layer 12 & $0.963$ & $0.938$ & $0.953$ & $0.875$ & $0.121$ & $0.156$ & $0.401$ & $0.412$ \\
Layer 13 & $0.956$ & $0.928$ & $0.944$ & $0.861$ & $0.099$ & $0.124$ & $0.372$ & $0.379$ \\
Layer 14 & $0.958$ & $0.924$ & $0.943$ & $0.858$ & $0.102$ & $0.125$ & $0.378$ & $0.382$ \\
Layer 15 & $0.961$ & $0.924$ & $0.947$ & $0.864$ & $0.100$ & $0.124$ & $0.380$ & $0.386$ \\
Layer 16 & $0.957$ & $0.919$ & $0.932$ & $0.834$ & $0.105$ & $0.128$ & $0.360$ & $0.365$ \\
Layer 17 & $0.983$ & $0.964$ & $0.974$ & $0.919$ & $0.128$ & $0.157$ & $0.433$ & $0.441$ \\
Layer 18 & $0.972$ & $0.938$ & $0.950$ & $0.853$ & $0.081$ & $0.107$ & $0.326$ & $0.334$ \\
\midrule
Not blocked & $0.958$ & $0.913$ & $0.928$ & $0.802$ & $0.073$ & $0.095$ & $0.284$ & $0.289$ \\
\bottomrule
\end{tabular}
\endgroup
\par\vspace{0.4em}
\begin{minipage}{\linewidth}
\footnotesize\raggedright
\textit{Note.} Values use 50 face and 50 object source images from the held-out analysis set, not used in the steering experiments. In the named layer and all later layers, attention from every text-token position to every image-token position was blocked; attention among image tokens and among text tokens was unchanged. Blocking from layer 1 removes all access to the image, so the response is the same for every stimulus. With attention blocked from layer 5 or earlier, no face image in any version was categorised as a face ($P(\mathrm{face}) > 0.5$); with attention blocked from layer 8 or later, every face image in every version was.
\end{minipage}
\end{table*}

\end{document}